\documentclass[10pt,twocolumn,letterpaper]{article}

\usepackage{cvpr}              

\usepackage{float}

\usepackage{tcolorbox}
\tcbuselibrary{skins}

\newtcolorbox{supppromptbox}{
    enhanced,width=\textwidth,colback=white,colframe=black!75,
    boxrule=0.5pt,arc=3pt,left=8pt,right=8pt,top=7pt,bottom=7pt,
    before skip=0pt,after skip=0pt,
    fontupper=\fontsize{8.5}{10}\selectfont,
    before upper={\parindent=0pt\parskip=0pt\raggedright}
}

\usepackage[plain]{algorithm}
\usepackage{algpseudocode} 

\definecolor{cvprblue}{rgb}{0.21,0.49,0.74}
\usepackage[pagebackref,breaklinks,colorlinks,allcolors=cvprblue]{hyperref}

\def\confName{CVPR}
\def\confYear{2027}
\newcommand{\METHOD}{Fuse-to-Imagination}

\title{\METHOD{}: Geometrically Grounded Progressive Spatial Reasoning}

\author{
\textbf{Haoyu Guo}$^{1}$, \textbf{Zeren Chen}$^{1}$, \textbf{Xiaoya Lu}$^{2}$, \textbf{Lehan He}$^{1,3}$,\\
\textbf{Guanxu Chen}$^{2}$, \textbf{Jing Shao}$^{4\dagger}$, \textbf{Zhelun Shi}$^{1}$, \textbf{Lu Sheng}$^{1\dagger}$\\[4pt]
$^{1}$Beihang University \quad $^{2}$Shanghai Jiao Tong University\\
$^{3}$Shanghai Innovation Institute \quad $^{4}$Shanghai Artificial Intelligence Laboratory
\\[2pt]
{\small $^{\dagger}$Corresponding authors.}
\\
Project page:
\href{https://littttlered.github.io/fuse-to-imagination/}
{{\texttt{https://littttlered.github.io/fuse-to-imagination/}}}
}

\begin{document}
\maketitle
\begin{abstract}
Multi-view spatial reasoning requires integrating partial observations of a scene and interpreting spatial relationships across viewpoints.
Recent work has explored using unified multimodal models (UMMs) to interleave textual reasoning with generated views.
However, intermediate views generated directly from partial observations may distort scene geometry or fail to reveal the spatial relationships needed to answer the question, especially when the relevant evidence is spread across input views.
We propose \METHOD{}, a geometrically grounded reasoning paradigm that couples progressive scene fusion with task-adaptive viewpoint imagination in UMMs.
The model integrates complementary observations into fused scene views, using earlier fused views as context for subsequent fusion steps.
When the question calls for a specific viewpoint, the model uses the scene context to imagine a target view from that perspective.
It interleaves these visual states with textual planning and interpretation to derive the answer.
To internalize this paradigm into UMMs, we construct approximately 31K interleaved reasoning trajectories using a pipeline that plans task-specific camera poses and uses reconstructed 3D geometry to guide view synthesis and verify candidate views.
Fine-tuned on these trajectories, BAGEL-7B-MoT achieves a mean accuracy of 47.9\% across multiple spatial reasoning benchmarks, an 18.9\% relative improvement over the strongest baseline, demonstrating the effectiveness of our paradigm for robust multi-view spatial reasoning.
\end{abstract}
\section{Introduction}
\label{sec:intro}

Spatial intelligence~\cite{yang2025thinking,wang2025mindcube,yang2025mmsi,daxberger2025mmspatial,zhang2025spar}, the ability to perceive, understand, and reason about spatial relationships in 3D environments, underpins real-world applications such as robotics~\cite{chen2024spatialvlm,huang2023voxposer,qu2025spatialvla} and autonomous driving~\cite{li2024bevformer,li2024fast,jiang2023vad}.
In these settings, observations from different viewpoints often reveal complementary but incomplete portions of the scene. 
Multi-view spatial reasoning therefore requires integrating these partial observations into a coherent scene understanding and judging spatial relationships from different positions and viewing directions~\cite{yang2025mmsi,wang2025mindcube,xu2026mvstride}.

\begin{figure*}[t]
\centering
\includegraphics[width=1\linewidth]{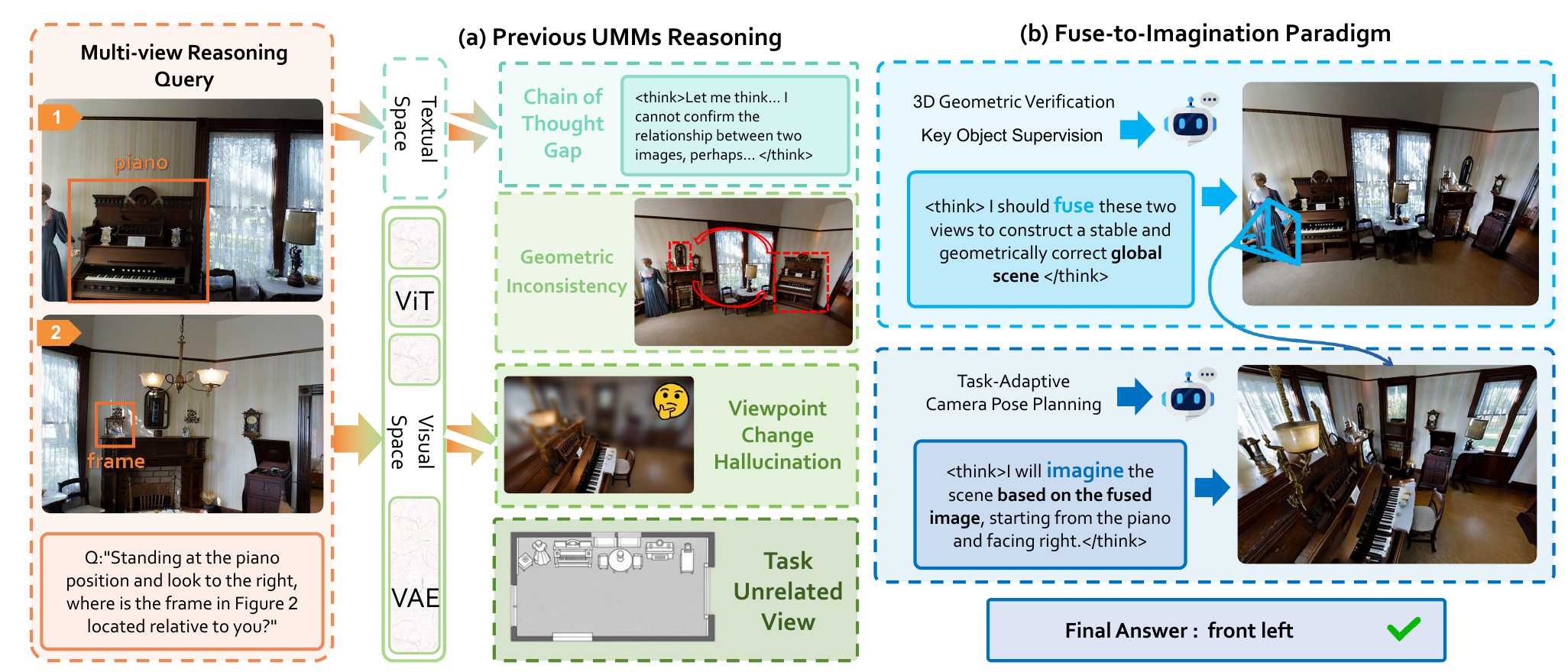}
\caption{
\textbf{Overview.}
\textbf{(a)} Text-based reasoning may lose cross-view geometric information, while unconstrained visual generation may produce intermediate views that are geometrically inconsistent or irrelevant to the reasoning task.
\textbf{(b)} Ours \METHOD{} paradigm progressively consolidates multi-view observations and generates task-adaptive visual states under geometric guidance, enabling more coherent interleaved spatial reasoning.
·}
\label{fig:teaser}
\end{figure*}

Text-based chain-of-thought (CoT) reasoning~\cite{wei2022chain} can lose the fine-grained geometric information needed for these tasks~\cite{kancheti2026cotspatial,chen2025gca}.
Inspired by human mental imagery~\cite{shepard1971mental,kosslyn1978visual,wang2025mindcube}, recent approaches~\cite{bigverdi2026ipt,li2026spatialimaginer,yang2026vdrop,gu2025thinkmorph,li2025zebracot} use unified multimodal models (UMMs)~\cite{deng2025bagel,diao2026sensenovau1,ai2026llada2uni} to reason with interleaved text and generated images.
As illustrated in \cref{fig:teaser}, intermediate visual imagination can help a model relate a picture frame to a piano observed in another image and judge where the frame would appear when standing at the piano and looking to the right.
However, synthesizing useful intermediate views requires both revealing the spatial relationships relevant to the question and faithfully integrating information from the available observations.
How to organize visual imagination to meet these requirements remains a central challenge.

We argue that effective interleaved visual reasoning in multi-view environments should follow three principles.
\textbf{\textit{(1) Task Relevance.}}
The camera position and viewing direction should follow from the spatial relationship queried by the question.
VDrop~\cite{yang2026vdrop} studies the choice of intermediate representation by comparing panoramic, top-down, and point-matching renderings under prescribed setups.
Its main formulation does not explicitly address planning camera positions and viewing directions tailored to individual spatial questions.
\textbf{\textit{(2) Geometric Consistency.}}
Intermediate views should preserve the object locations, relative orientations, and scene structure supported by the input observations. 
SpatialImaginer~\cite{li2026spatialimaginer} uses VLMs to assess the plausibility of generated BEV and POV images, without explicit verification against 3D scene geometry.
\textbf{\textit{(3) Progressive Spatial Imagination.}}
Visual imagination should build on progressively consolidated scene context. 
A task-relevant target view may share little visual content with any single input image, which makes direct synthesis challenging and cause hallucination, since it must reconcile these partial cues while inferring unobserved content~\cite{tseng2023consistentviews,zhou2025stablevirtualcamera}.
However, VDrop and SpatialImaginer primarily generate intermediate views directly from the inputs, without explicitly modeling progressive scene consolidation.

Guided by these principles, we introduce \METHOD{}, a geometrically grounded reasoning paradigm that couples progressive scene fusion with task-adaptive viewpoint imagination in UMMs.
Given a spatial question and multiple scene images, the model progressively generates BEV-like views to consolidate complementary observations into a global scene context. 
When multiple fusion steps are needed, each later step can use earlier fused views together with additional input views, carrying forward the spatial evidence already integrated.
If the question requires a particular viewpoint, the model uses the accumulated scene context to imagine a target view from the relevant position and viewing direction.
It interleaves the generated views with textual planning and interpretation to arrive at the answer.
To teach UMMs this reasoning paradigm, we develop a geometry-grounded data pipeline.
The pipeline reconstructs 3D geometry from the input views, uses it to guide progressive fusion, and plans question-specific camera poses for target-view synthesis when needed.
It also uses the reconstructed geometry to verify candidate fusion and target views before incorporating accepted views into interleaved reasoning trajectories.
We fine-tune BAGEL-7B-MoT on approximately 31K such trajectories constructed from five existing datasets~\cite{xu2026mvstride,wang2025mindcube,zhang2025spar,li2025spatialladder,daxberger2025mmspatial}.

Our contributions are threefold.
\begin{itemize}
    \item We introduce \METHOD{}, an interleaved reasoning paradigm in which successive fusion steps accumulate spatial evidence and the fused scene context supports question-specific target-view generation.
    \item We develop a training data pipeline that combines task-specific camera planning with 3D geometry-guided view synthesis and verification, yielding approximately 31K interleaved reasoning trajectories.
    \item Across multiple spatial reasoning benchmarks, \METHOD{} improves mean accuracy by 7.6\% over the strongest baseline, with particularly large gains on tasks involving cross-view spatial relations and viewpoint changes.
\end{itemize}\textbf{}
\section{Related Work}
\label{sec:related_work}

\begin{figure*}[t]
    \centering
    \includegraphics[width=1\linewidth]{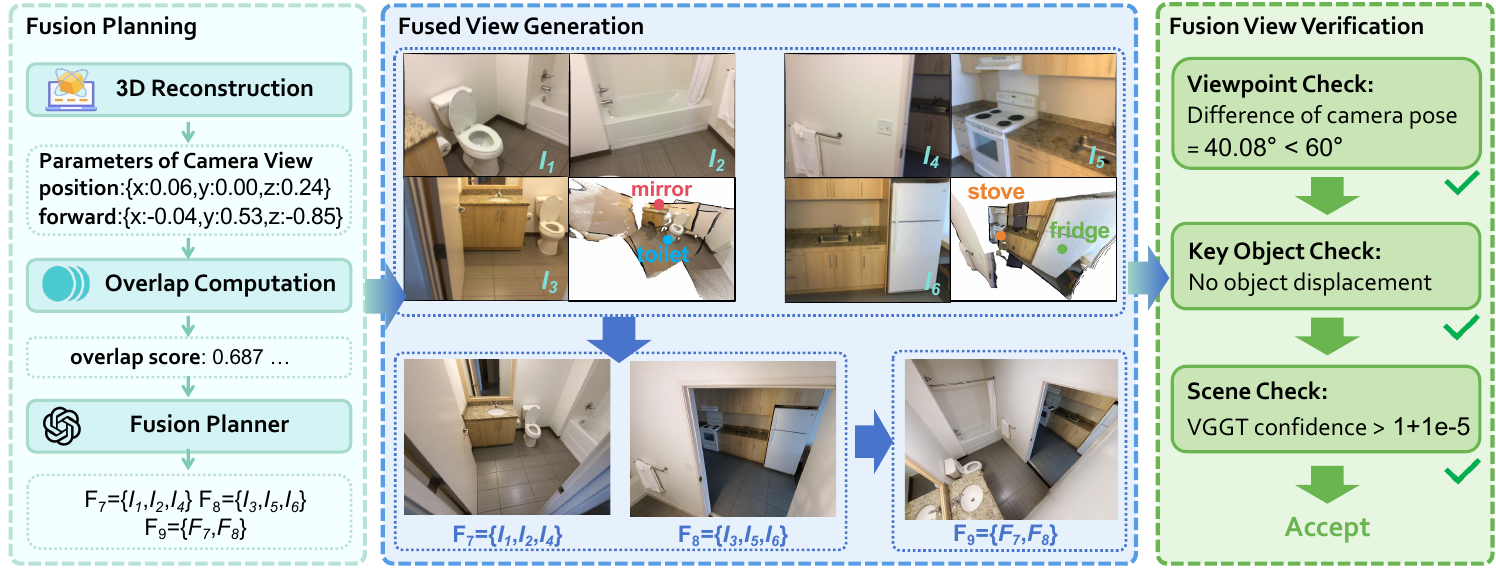}
    \caption{\textbf{Geometry-guided progressive scene fusion.} Camera parameters and cross-view overlap guide fusion planning. VGGT point-cloud renderings guide Seedream to synthesize fused views, which undergo viewpoint, object, and scene consistency checks before reuse. Accepted views are progressively combined into a global scene context.}
    \label{fig:fuse}
\end{figure*}

\subsection{Tool-Augmented Spatial Reasoning}
\label{sec:geometry_tool_reasoning}

To address the limited geometric representations of vision-language models for 3D spatial reasoning, existing research has primarily explored incorporating geometric priors and augmenting models with external tools.
Some methods, such as Think with 3D~\cite{chen2025thinkwith3d}, enhance spatial perception through depth, multi-view supervision, or latent 3D representations.
Others, including GCA~\cite{chen2025gca}, pySpatial~\cite{luo2026pyspatial}, and SpatialClaw~\cite{cho2026spatialclaw}, delegate spatial perception and geometric computation to external tools, integrating planning, execution, and feedback into a spatial reasoning framework.
With advances in generative models, recent work has further extended external feedback from explicit geometric information to generatable visual observations.
These methods~\cite{yang2025mindjourney,cao2025spatialdreamer,zhu2026thinkingimagination,liu2026spatialasm} leverage external world models or diffusion models to support active viewpoint exploration during reasoning.
These approaches demonstrate the value of explicit geometric constraints and additional visual evidence, but spatial operations typically still depend on external modules at inference time, rather than being performed natively within a unified multimodal model.

\subsection{Interleaved Visual Reasoning in UMMs}
\label{sec:interleaved_visual_reasoning}

Unified multimodal models (UMMs) offer a new way to combine text and generated images within a single reasoning process, motivating research into their capacity for spatial imagination.
Early studies~\cite{li2025mvot,li2025zebracot,gu2025thinkmorph} explored interleaved text--image reasoning on general tasks such as object recognition, mathematical problems, and maze solving, where intermediate images primarily serve as a canvas for drawing auxiliary lines and bounding boxes.
More recent approaches have extended this capability to 3D spatial problems.
For example, VDrop~\cite{yang2026vdrop} and IPT~\cite{bigverdi2026ipt} use simulators to construct a range of predefined intermediate views, including panoramic and bird's-eye views, and investigate how models rely on these intermediate images.
Similarly, SpatialImaginer~\cite{li2026spatialimaginer} introduces a data formulation that combines difficulty-aware routing with novel-view imagination, allowing the model to determine the format and type of imagined images it needs.

\section{Methodology}
\label{sec:method}

\subsection{Problem Setup}
\label{subsec:preliminiaries}

\noindent\textbf{Multi-View Spatial Reasoning.}
Given a spatial question $Q$ and $N$ images $\mathcal I=(I_1,\ldots,I_N)$ of the same scene, the task is to predict an answer $A$.
We denote a labeled example by $x=(Q,\mathcal I,A^\star)$, where $A^\star$ is the ground-truth answer.

\vspace{+0.5mm}
\noindent\textbf{Interleaved Visual Reasoning.}
An interleaved reasoning trajectory alternates textual reasoning with intermediate view generation before producing the answer.
Each reasoning state $s_n=(T_n,Z_n)$ pairs a textual reasoning step $T_n$ with the intermediate view $Z_n$ generated after it.
For $M$ such states, the trajectory is
\begin{equation}
\tau=(s_1,\ldots,s_M,A).
\label{eq:interleaved_trajectory}
\end{equation}
At step $n$, the model uses the question, input views, and preceding states $s_{<n}=(s_1,\ldots,s_{n-1})$ to generate $T_n$.
It then generates $Z_n$ conditioned on the same context and $T_n$.

\subsection{\METHOD{}}
\label{subsec:fuse_to_imagination}

Given multiple input views with limited overlap, directly generating a task-relevant target view is challenging.
The model must integrate spatial evidence distributed across partial observations while rendering the scene from a new viewpoint~\cite{tseng2023consistentviews,zhou2025stablevirtualcamera}.
We therefore first build a global scene context, as illustrated in \cref{fig:teaser}(b).
To handle limited overlap, we fuse groups of views progressively so that later steps can build on evidence consolidated by earlier ones.
Let $K$ denote the number of fusion steps.
At fusion step $n$, the model generates a BEV-like fused view $F_n$ by combining selected original views, earlier fused views, or both.
The fused views form the first $K$ intermediate views of the trajectory, so $Z_n=F_n$ for $1\leq n\leq K$.

If the question requires reasoning from a specific viewpoint, the model uses the fused scene context to generate a target view $Z_{K+1}$.
The target camera position and viewing direction are chosen to reveal the spatial relationship queried by the question.
When a target view is generated, the model uses it to predict the answer $A$. Otherwise, it answers directly from the fused scene context.
To teach this reasoning process, we construct interleaved training trajectories with geometrically verified intermediate views.

\subsection{Geometry-Guided Training Data Construction}
\label{subsec:data_construction}

\begin{figure*}[t]
    \centering
    \includegraphics[width=1\linewidth]{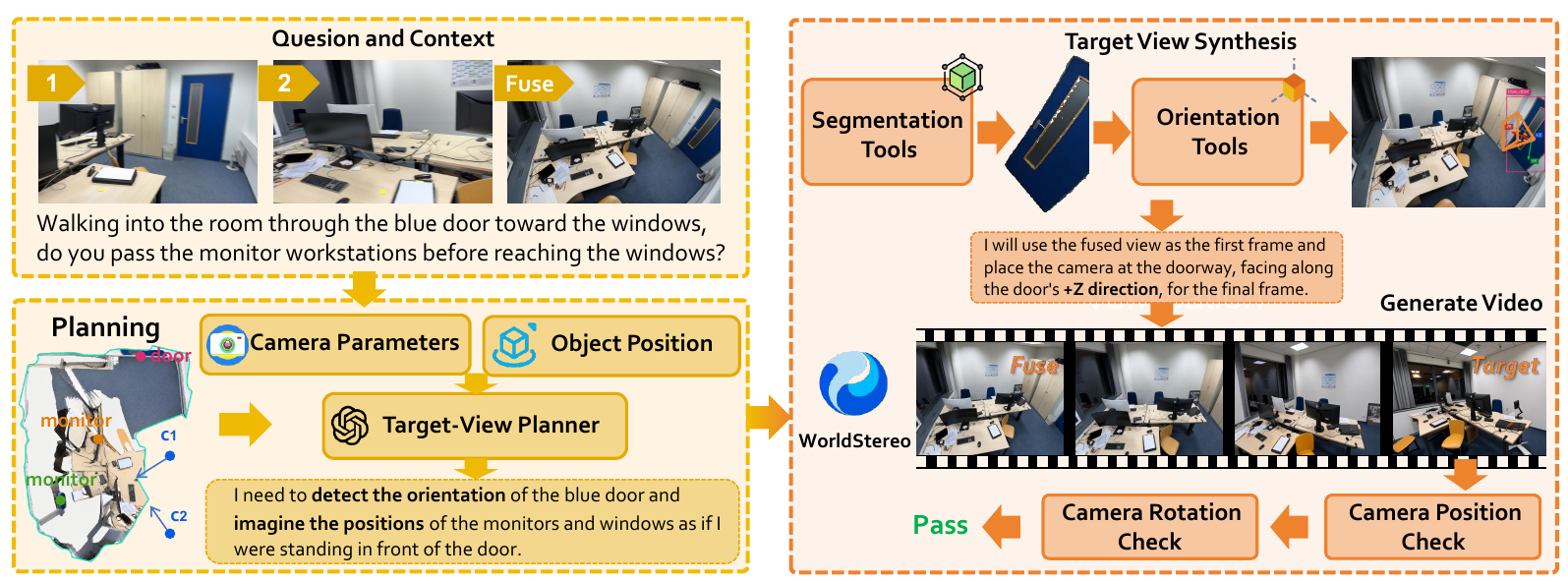}
    \caption{\textbf{Task-adaptive target-view synthesis.} The planner uses the question, fused scene context, and reconstructed geometry to specify a target camera pose. Segmentation and orientation tools support object-centered reference frames when needed. WorldStereo synthesizes the target view using the planned pose and geometric guidance.}
    \label{fig:target}
\end{figure*}

Given a labeled example $x=(Q,\mathcal I,A^\star)$, we construct a training trajectory in the format of \cref{eq:interleaved_trajectory}.
We first generate and verify fused views (\cref{fig:fuse}), then synthesize and verify a target view when the question calls for one (\cref{fig:target}).
We pair each verified intermediate view $Z_n$ with a teacher-generated text step $T_n$ to form $s_n=(T_n,Z_n)$. The trajectory ends with the ground-truth answer $A^\star$.

\subsubsection{Progressive Scene Fusion}
\label{subsec:scene_fusion}

We plan the full sequence of $K$ fusion steps before generating any fused views.
We then generate and verify the views in order to obtain $F_1,\ldots,F_K$.

\vspace{+0.5mm}
\noindent\textbf{Fusion Planning.}
Given the original input views $\mathcal I$, fusion planning returns an ordered sequence of source-view sets $(S_1,\ldots,S_K)$.
Each $S_n$ specifies the sources for step $n$, drawn from the original views $I_i$ and references to earlier fusion outputs $F_j$ with $j<n$.
With two input views, the plan consists of a single step with $S_1=\{I_1,I_2\}$.
With more than two input views, we enumerate all subsets of the $N$ original views with sizes ranging from $2$ to $N$.
For each subset, we jointly reconstruct its views using VGGT~\cite{wang2025vggt} and compute an overlap ratio.
A frontier VLM uses the overlap ratios and the original camera positions and viewing directions to select the source views for each step.
The plan refers to earlier outputs by their step indices. For example, $S_1=\{I_1,I_2\}$ and $S_2=\{I_3,I_4,F_1\}$ specify a two-step plan that reuses the first fused view.
We cap the plan at three fusion steps to limit the length of the resulting interleaved reasoning trajectory.

\vspace{+0.5mm}
\noindent\textbf{Fused View Generation.}
At fusion step $n$, we generate a candidate fused view $\tilde F_n$ from the source views in $S_n$.
We obtain a joint VGGT reconstruction of these views, reusing the reconstruction from fusion planning when available.

To guide image generation, we render the reconstructed point cloud from a BEV-like virtual camera.
Since the source views may cover different parts of the scene, we choose a camera that captures as much reconstructed geometry as possible from directions supported by the source observations.
We score each candidate camera $c$ as
\begin{equation}
\sigma_n(c)=\left|\left\{p\in\hat{\mathcal G}_n\cap V(c):\theta_p(c)<90^\circ\right\}\right|.
\label{eq:fusion_visibility}
\end{equation}
Here, $\hat{\mathcal G}_n$ is the point cloud reconstructed from the views in $S_n$, and $V(c)$ is the set of points visible from camera $c$.
The angle $\theta_p(c)$ measures the difference between the viewing direction toward $p$ from camera $c$ and the reference direction for $p$ from the source observations.
We use the highest-scoring camera to render the point cloud.

We condition Seedream~\cite{bytedance2026seedream5pro} on the point-cloud rendering and a text prompt to synthesize the fused image. 
If large white regions remain due to incomplete coverage in the source views, we use a second generation pass to fill them with visually coherent background. 
The resulting candidate $\tilde F_n$ then undergoes geometric verification.

\vspace{+0.5mm}
\noindent\textbf{Fusion View Verification.}
To limit the propagation of geometric errors that can arise even in geometry-guided synthesis~\cite{zhang2026worldstereo,bengtson2025geometricrefinement}, we verify each candidate $\tilde F_n$ before it can be used in later fusion steps.
We jointly reconstruct $\tilde F_n$ and its source views $S_n$ with VGGT and use the resulting geometry for three checks.

\begin{itemize}
\item \textbf{Viewpoint Consistency.}
We align the recovered camera coordinate system with the one used for point-cloud rendering. 
We then compare the recovered camera orientation of $\tilde F_n$ with the intended orientation.
\vspace{+0.5mm}
\item \textbf{Object Consistency.}
We match key objects across $\tilde F_n$ and $S_n$ and back-project their image locations into the joint reconstruction.
We compare the directions of the corresponding camera rays to detect potential object displacement.
\vspace{+0.5mm}
\item \textbf{Scene Consistency.}
We use VGGT point-cloud confidence as a proxy for geometric reliability and reject candidates with low reconstruction confidence.
\end{itemize}

A candidate that fails verification may be regenerated within a fixed retry budget. 
Once $\tilde F_n$ passes all three checks, we retain it as $F_n$ and make it available to later fusion steps that reference it.

\subsubsection{Target View Synthesis}
\label{sec:target_synthesis}

When a question requires reasoning from a particular viewpoint, we use the fused scene context from \cref{subsec:scene_fusion} to plan a view that reveals the queried spatial relationship.
We then render and verify that view.

\noindent\textbf{Viewpoint Planning.}
Given the question and the original input views, a VLM determines whether a target view is needed to answer the question.
If so, the VLM plans the target viewpoint using the question, the original input views, the fused scene context, and geometric information derived from a joint VGGT reconstruction $\hat{\mathcal G}$ of the original input views.
This geometric information includes the scene dimensions, source camera poses, and 3D locations of key objects.
We also provide an annotated top-down view that shows the scene boundary, source camera positions and viewing directions, and key object locations in a common layout.
When the question specifies an object-centered reference frame, we use segmentation and object pose estimation tools~\cite{ravi2024sam2,wang2024orientanything} to estimate the positions and orientations of the relevant objects.
We prompt the VLM to return a camera pose matrix encoding a position and orientation that reveal the queried spatial relationship.

\vspace{+0.5mm}
\noindent\textbf{Target View Rendering.}
We first check the position and orientation of the candidate camera pose returned by VLM in the reconstructed scene.
The camera center must lie within the scene boundaries and occupy a feasible location.
For example, we reject poses with the camera center inside a wall.
We also reject poses that face entirely unobserved regions.
Once the candidate pose passes the feasibility checks, we use WorldStereo~\cite{zhang2026worldstereo}, a camera-controlled video generation model, to synthesize the target view.
We select the original image captured from the pose closest to the target pose as the first frame.
We provide the reconstructed point cloud $\hat{\mathcal G}$ as a conditioning input and specify the target pose as the desired camera pose of the final frame.
We take the final frame as the candidate target view for geometric verification.

\vspace{+0.5mm}
\noindent\textbf{Target View Verification.}
We use VGGT to jointly reconstruct the candidate target view, the original input images, and the verified fused views from \cref{subsec:scene_fusion}.
We compare the recovered camera rotation and center of the candidate with those of the planned pose.
We accept the candidate if
\begin{equation}
\begin{aligned}
d_{\mathrm{SO}(3)}(\hat R_t,R_t^\star)
&\leq \epsilon_{\mathrm{view}},\\
\frac{\|\hat{\mathbf c}_t-\mathbf c_t^\star\|_2}
{s_{\hat{\mathcal G}}}
&< \epsilon_{\mathrm{pos}}.
\end{aligned}
\label{eq:target_view_verification}
\end{equation}
where $\hat R_t$ and $\hat{\mathbf c}_t$ are the recovered rotation and camera center expressed in the planning coordinate system, and $R_t^\star$ and $\mathbf c_t^\star$ are their planned counterparts.
We normalize the camera-center error by the scene scale $s_{\hat{\mathcal G}}$ of the reconstruction used for planning.
If verification fails, we replan and regenerate within a fixed retry budget.

\subsubsection{Trajectory Assembly}
\label{sec:interleaved_cot}

\begin{table*}[t]
\centering
\includegraphics[width=\textwidth]{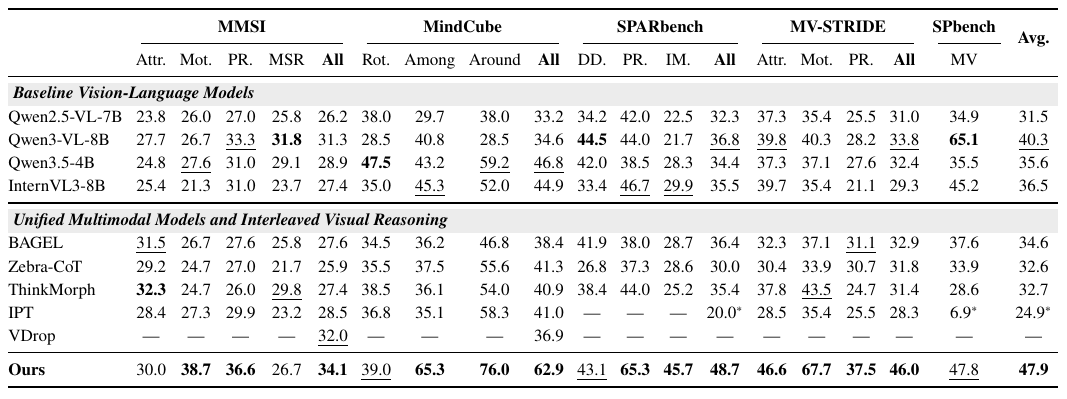}
\caption{
\textbf{Performance Comparison on 5 Spatial Reasoning Benchmarks.} 
Bold and underlined values indicate the best and second-best results, respectively. 
In SPARbench, ``DD.'', ``PR.'', and ``IM.'' denote depth/distance, spatial relations/positions, and imagination/motion, respectively. 
$^{*}$ IPT is restricted to A/B/C/D outputs and cannot answer non-multiple-choice questions.
}
\label{tab:main_results}
\end{table*}

For each labeled example $x=(Q,\mathcal I,A^\star)$, we collect the verified fused views from \cref{subsec:scene_fusion} and any verified target views from \cref{sec:target_synthesis}.
We order them by their dependencies to form the intermediate-view sequence $\mathcal Z=(Z_1,\ldots,Z_M)$.
For each view $Z_n$, the planning VLM provides a rationale $P_n$ explaining why the corresponding fusion step or target viewpoint is useful.
We use GPT-6 Luna~\cite{openai2026gpt6luna} as the teacher model $W$ to generate the corresponding text step $T_n$:
\begin{equation}
T_n \sim p_W(\,\cdot \mid x,P_n,T_{<n},Z_{<n}),
\label{eq:interleaved_teacher}
\end{equation}
where $p_W$ is the teacher's conditional distribution and $T_{<n}$ and $Z_{<n}$ are the preceding text steps and views.
Following \cref{eq:interleaved_trajectory}, we place each $T_n$ immediately before its corresponding view $Z_n$ and end the training trajectory with the ground-truth answer $A^\star$.

We apply this pipeline to multi-view question--answer examples from MV-STRIDE~\cite{xu2026mvstride}, MindCube-train~\cite{wang2025mindcube}, SPAR-7M-RGBD~\cite{zhang2025spar}, SpatialLadder~\cite{li2025spatialladder}, and CA-VQA~\cite{daxberger2025mmspatial}.
For sources shared with our evaluation benchmarks, we construct trajectories only from the designated training splits.
This yields approximately 31K interleaved reasoning trajectories for spatial fine-tuning.

\subsection{Training and Inference}
\label{subsec:training_inference}

\noindent\textbf{Training.}
We fine-tune BAGEL-7B-MoT~\cite{deng2025bagel} in two stages.
We first warm up the model on Zebra-CoT~\cite{li2025zebracot} so that it learns when to invoke image generation during textual reasoning.
We then fine-tune the model on the geometry-verified trajectories from \cref{sec:interleaved_cot} to teach it to progressively fuse complementary observations and imagine a task-specific target view when needed.
Training configurations are provided in \cref{sec:implementation}.

\vspace{+0.5mm}
\noindent\textbf{Inference.}
Given a question and the original input views, the fine-tuned model begins by generating text.
When it emits a visual-start token, it switches to image generation and appends the resulting view to the reasoning context.
The model then resumes text generation conditioned on the updated context.
It can repeat this process to generate further fusion views or a task-specific target view before producing the final answer.
The geometry-guided data pipeline provides supervision during training, and the fine-tuned model generates the entire reasoning trajectory autonomously at inference.
\section{Experiments}
\label{sec:experiments}

\subsection{Implementation Details}
\label{sec:implementation}

\noindent\textbf{Training Setup.}
Following the two-stage procedure in \cref{subsec:training_inference}, we warm up BAGEL-7B-MoT~\cite{deng2025bagel} for 1,500 steps on 182K interleaved examples from Zebra-CoT~\cite{li2025zebracot}, using its official training configuration.
We then fine-tune the model on approximately 31K interleaved text--image trajectories constructed from MV-STRIDE~\cite{xu2026mvstride}, MindCube-train~\cite{wang2025mindcube}, SPAR-7M-RGBD~\cite{zhang2025spar}, SpatialLadder~\cite{li2025spatialladder}, and CA-VQA~\cite{daxberger2025mmspatial}.
For datasets that also contribute to our evaluation, we use their designated training splits and exclude all evaluation samples.
For the second stage, we train for 1,050 steps using AdamW with a fixed learning rate of $1\times10^{-5}$ and a maximum context length of 60,000 tokens.
We set both loss weights to one ($\lambda_{\mathrm{ce}}=\lambda_{\mathrm{mse}}=1$).
We keep both the ViT and VAE streams active for original and generated images.
We disable visual conditioning dropout to preserve the visual evidence needed to answer the question.

\vspace{+0.5mm}
\noindent\textbf{Evaluation Benchmarks and Baselines.} 
We evaluate \METHOD{} on MMSI-Bench~\cite{yang2025mmsi}, MindCube-tiny~\cite{wang2025mindcube}, SPARbench~\cite{zhang2025spar}, SPbench-MV~\cite{li2025spatialladder}, and 500 questions randomly sampled from the MV-STRIDE test set~\cite{xu2026mvstride}.
We compare with similarly sized general-purpose VLMs~\cite{bai2025qwen25vl,bai2025qwen3vl,zhu2025internvl3}, the original BAGEL-7B-MoT, and BAGEL-based interleaved reasoning methods~\cite{li2025zebracot,gu2025thinkmorph,bigverdi2026ipt,yang2026vdrop}.
We report overall and per-category accuracy.

\subsection{Main Results}
\label{sec:main_results}

As shown in \cref{tab:main_results}, \METHOD{} leads the evaluated interleaved reasoning methods on all five benchmarks and ranks first overall on four. 
It achieves a mean accuracy of 47.9\%, compared with 40.3\% for Qwen3-VL-8B.

\vspace{+0.5mm}
\noindent\textbf{Higher Accuracy on Cross-View Relations.}
On MindCube-tiny, the largest gains occur in the ``Among'' and ``Around'' settings. 
In these settings, objects visible in one image may be occluded or fall outside the field of view in another~\cite{wang2025mindcube}. 
Judging their relative positions requires combining cues across images, which is the role of scene fusion in \METHOD{}.

\vspace{+0.5mm}
\noindent\textbf{Stronger Reasoning from New Viewpoints.}
On SPARbench, the gains concentrate in ``Spatial Relations/Positions'' and ``Imagination/Motion''. 
The spatial imagination tasks include judging how an object's relative position changes after the observer moves to a specified viewpoint~\cite{zhang2025spar}.
This pattern is consistent with the role of task-specific target views in making the queried relationship visible. 
Performance on ``Depth/Distance'' remains close to the strongest baseline.

\begin{table}[t]
\centering
\includegraphics[width=\linewidth]{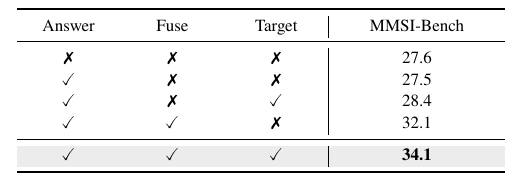}
\caption{
\textbf{Effect of Visual Supervision on MMSI-Bench.}
}
\label{tab:supervision_ablation}
\end{table}

\vspace{+0.5mm}
\noindent\textbf{Gains Extend to Held-Out MMSI-Bench.}
On held-out MMSI-Bench, \METHOD{} improves over the original BAGEL by 6.5 percentage points overall.
Relative to BAGEL, the largest gains are on motion and spatial relation reasoning, at 12.0 and 9.0 points, respectively.
This pattern suggests that improvements in the capabilities targeted by our supervision carry over to a held-out benchmark.

\subsection{Ablation Study}
\label{sec:ablations}

To investigate the effectiveness of \METHOD{}, we conduct a series of ablation studies.
We first assess the contributions of fusion and target-view supervision to spatial reasoning.
We then test whether the generated views improve accuracy when supplied to other models.
To examine training data quality, we measure fusion success under different guidance settings and analyze which candidates are rejected during verification.
Finally, we compare intermediate views across methods and show how successive fusion steps combine complementary observations.

\vspace{+0.5mm}
\noindent\textbf{Effect of Visual Supervision.}
We compare four SFT variants on held-out MMSI-Bench using the same source examples and optimization settings.
We vary which visual steps are included in the training trajectories, yielding answer-only, fusion-only, target-view-only, and combined variants.
As shown in \cref{tab:supervision_ablation}, answer-only SFT performs nearly identically to the original BAGEL.
Fusion supervision provides the larger standalone gain of 4.6 percentage points over answer-only SFT, compared with 0.9 points for target-view supervision.
Adding target-view supervision to fusion gives a further 2.0-point gain, reaching 34.1\%.
This pattern is consistent with the complementary roles of the two forms of supervision.
Fusion steps teach the model to consolidate spatial cues distributed across the input views.
Target-view steps teach it to use the fused scene context to reason from the viewpoint specified by the question.
The combined trajectories supervise this full sequence, from integrating the observations to interpreting the queried relationship in the requested reference frame.

\begin{table}[t]
\centering
\includegraphics[width=\linewidth]{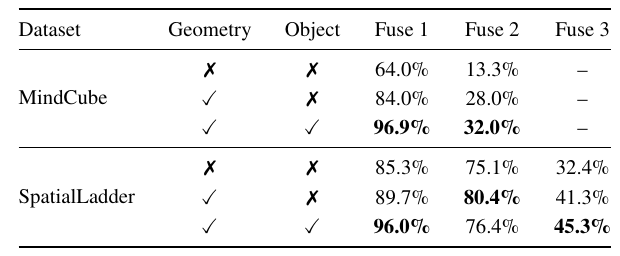}
\caption{
\textbf{Verification Pass Rates (\%) at each Fusion Step under Different Guidance Settings.} 
``Geometry'' denotes guidance based on reconstruction confidence and camera constraints. 
``Object'' denotes additional object-level spatial guidance.
}
\label{tab:fusion_verification}
\end{table}

\begin{figure}[t]
\centering
\includegraphics[width=\linewidth]{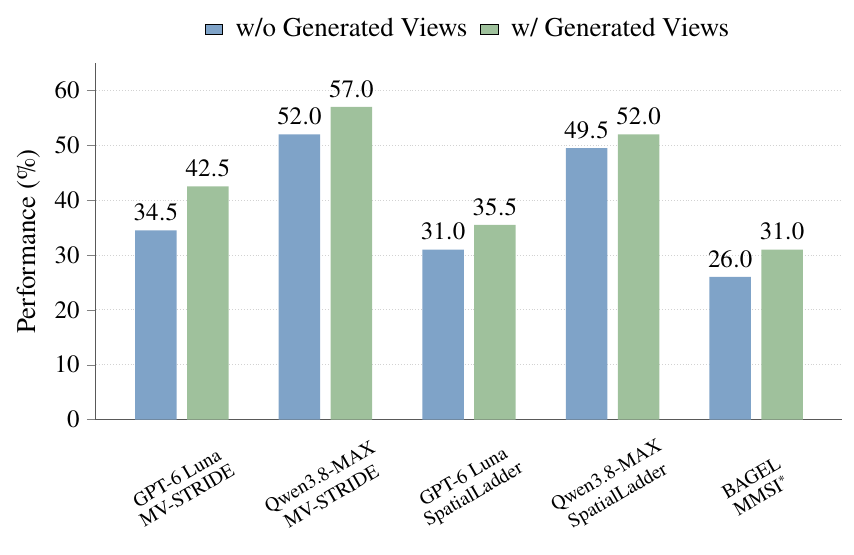}
\caption{
\textbf{Effect of Generated Views on Spatial Reasoning Accuracy.}
Each pair of bars compares accuracy using the original inputs alone with accuracy after adding the verified intermediate views.
$^{*}$ indicates that BAGEL was evaluated on a subset of MMSI-Bench.
}
\label{fig:generated_views_vlms}
\end{figure}

\begin{figure*}[!t]
\centering
\includegraphics[width=\textwidth]{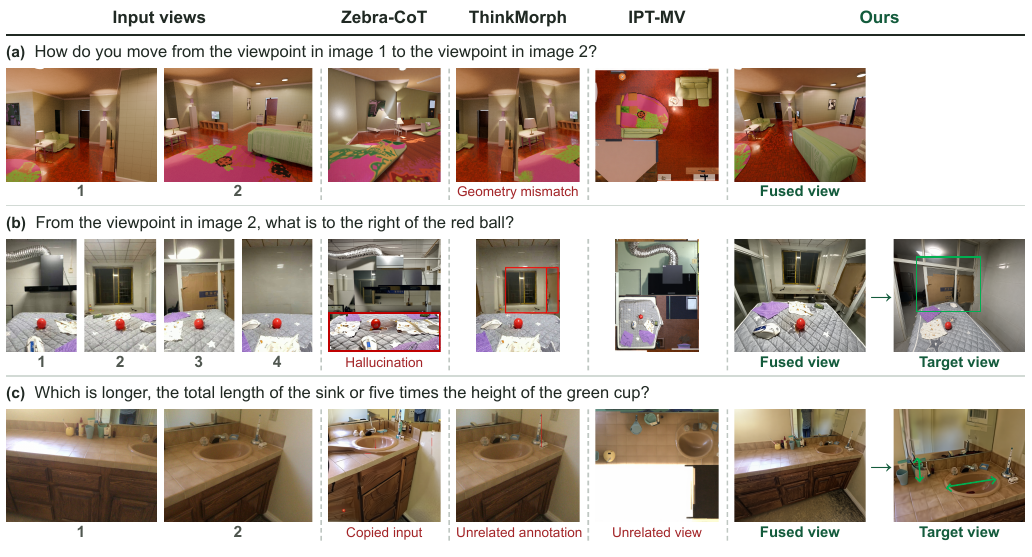}
\caption{
\textbf{Qualitative Comparison of Generated Intermediate views.}
Each row shows the original input views and the views generated by the compared methods.
\METHOD{} generates only a fused view in (a) and adds a question-specific target view in (b) and (c).
}
\label{fig:qualitative}
\end{figure*}

\vspace{+0.5mm}
\noindent\textbf{Effect of Generated Views.}
To assess the quality of our generated views as spatial evidence, we supply the verified fused views and any verified target views to different models at evaluation time.
We compare each model's accuracy using the original inputs alone with its accuracy after adding these views.
We evaluate GPT-6 Luna and Qwen3.8-MAX on MV-STRIDE and SPbench-MV, and BAGEL on a subset of MMSI-Bench.
As shown in~\cref{fig:generated_views_vlms}, adding the generated views improves accuracy in all five model--benchmark comparisons.
The largest gains occur on MV-STRIDE, where GPT-6 Luna and Qwen3.8-MAX improve by 8.0 and 5.0 percentage points, respectively.
The gains across models support the central premise of \METHOD{} that progressively constructed views can integrate spatial cues from partial observations to answer the question.

\vspace{+0.5mm}
\noindent\textbf{Quality of Fusion Candidates.}
\Cref{tab:fusion_verification} reports verification pass rates for three settings: no guidance, geometric guidance alone, and geometric guidance combined with object guidance.
Geometric guidance raises the pass rate at every reported fusion step on both MindCube and SpatialLadder.
Adding object guidance gives its largest gains in the first step, bringing pass rates to at least 96\% on both datasets.
In later steps, object guidance raises the second-step pass rate on MindCube from 28.0\% to 32.0\% and the third-step pass rate on SpatialLadder from 41.3\% to 45.3\%.
We also analyze why fusion candidates fail verification, as summarized in \cref{tab:error_statistics}.
Across the five data sources, verification rejects 37.2\% of fusion candidates.
Geometric inconsistencies are the most common reason for rejection overall.
The variation across sources illustrates why the pipeline checks both scene geometry and object consistency before retaining fused views for training.

\begin{table}[t]
\centering
\includegraphics[width=\linewidth]{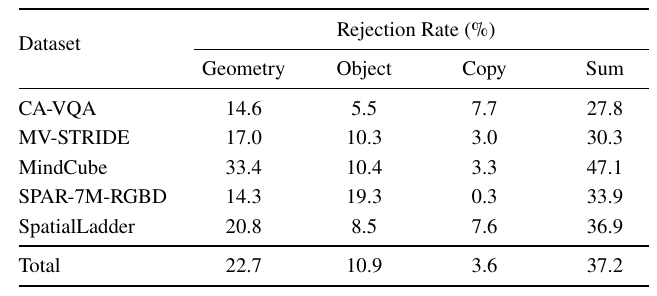}
\caption{
\textbf{Fusion-candidate Rejection Rates (\%) by Data Source and Failure Type.} 
``Geometry'', ``Object'' and ``Copy'' denote geometric, object inconsistencies and duplicated content, respectively.
}
\label{tab:error_statistics}
\end{table}

\vspace{+0.5mm}
\noindent\textbf{Qualitative Results.}
\Cref{fig:qualitative} compares intermediate views generated from the same inputs.
In (a), \METHOD{} uses only a fused view, which brings landmarks from both inputs into a common scene layout to help infer the motion between the two viewpoints.
In (b) and (c), \METHOD{} uses the fused scene context to generate a question-specific target view.
The target view in (b) shows the red ball and the cardboard boxes from a perspective that clarifies their left--right relation.
In (c), it frames the sink and the green cup together to support the comparison of the sink length with five times the cup height.

\section{Conclusion}
\label{sec:conclusion}

We introduced \METHOD{}, a geometrically grounded approach to progressive multi-view spatial reasoning with unified multimodal models.
The model fuses complementary observations into a shared scene context and uses it to imagine a question-specific target view when needed.
We train this behavior on approximately 31K interleaved reasoning trajectories constructed through geometry-guided view synthesis and verification.
\METHOD{} achieves a mean accuracy of 47.9\% across five benchmarks, with particularly strong gains on cross-view spatial relation and motion tasks.

\vspace{+0.5mm}
\noindent\textbf{Limitations.}
Constructing geometrically verified training trajectories adds offline computation because each candidate view may require repeated synthesis and reconstruction. 
At inference, the model generates intermediate views autonomously. 
Errors in these views, such as misplaced objects or distorted scene layouts, can propagate to the final answer. 
Our evaluation focuses on static scenes. Extending this setting to dynamic scenes would also require tracking how spatial relationships change between observations.

\section*{LLM Usage Statement}

We used ChatGPT (OpenAI) to assist with the implementation and debugging of experimental code, as well as to improve the language, grammar, and clarity of portions of the manuscript. All research decisions, experimental results, and scientific claims were independently verified by the authors, who take full responsibility for the final content of this paper.

{
    \small
    \bibliographystyle{ieeenat_fullname}
    \bibliography{main}
}

\clearpage
\setcounter{page}{1}
\appendix
\setcounter{figure}{0}
\setcounter{table}{0}
\setcounter{equation}{0}
\renewcommand{\thefigure}{\Alph{figure}}
\renewcommand{\thetable}{\Alph{table}}
\renewcommand{\theequation}{\Alph{equation}}
\ifdefined\algorithm\else
    \floatstyle{plain}
    \newfloat{algorithm}{tbp}{loa}
    \floatname{algorithm}{Algorithm}
\fi
\floatstyle{ruled}
\restylefloat{algorithm}
\algrenewcommand{\algorithmicrequire}{\textbf{Input:}}
\algrenewcommand{\algorithmicensure}{\textbf{Output:}}
\algrenewcommand{\algorithmicindent}{0.8em}
\algtext*{EndIf}
\algtext*{EndFor}
\setcounter{algorithm}{0}
\renewcommand{\thealgorithm}{\Alph{algorithm}}
\crefname{algorithm}{Alg.}{Algs.}
\Crefname{algorithm}{Alg.}{Algs.}
\maketitlesupplementary

\section{Algorithmic Details}
\label{sec:supp_algorithmic_details}

This section provides pseudocode for progressive scene fusion and task-adaptive target-view synthesis.
Both routines operate offline to construct visual evidence for interleaved reasoning supervision.

\subsection{Progressive Scene Fusion}
\label{sec:supp_fusion_pseudocode}

\cref{alg:supp_fusion_pseudocode} summarizes the procedure in \cref*{subsec:scene_fusion} of the main paper.
The planner specifies at most three fusion steps, each drawing on original views and previously accepted fusion outputs.
In the point-cloud-guided branch, rendering cameras are ranked by geometrically supported visibility, and Seedream~\cite{bytedance2026seedream5pro} generates fused views from the rendered geometry and source images.
The retry budget $B_f$ limits generation attempts for each Seedream fusion step.
Fusion terminates if no candidate passes verification within this budget.
\texttt{PostprocessIfNeeded} denotes an optional additional generation pass to complete incomplete regions or suppress unsupported artifacts.

\begin{algorithm}[H]
    \caption{Progressive scene fusion. Accepted fusion outputs can serve as inputs to subsequent steps.}
    \label{alg:supp_fusion_pseudocode}
    \fontsize{8}{9.2}\selectfont
    \begin{algorithmic}
        \Require Question $Q$, original views $\mathcal I=\{I_i\}_{i=1}^{N}$, retry budget $B_f$
        \Ensure Verified fused views $\mathcal F=(F_1,\ldots,F_K)$
        \State $\hat{\mathcal G}\gets\operatorname{VGGT}(\mathcal I)$; $\mathcal F\gets()$
        \If{$N=2$}
            \State $S_{1:K}\gets(\{I_1,I_2\})$
        \Else
            \State $S_{1:K}\gets\operatorname{Plan}(Q,\mathcal I,\hat{\mathcal G})$, $K\leq3$
        \EndIf
        \For{$n=1,\ldots,K$}
            \State Resolve $S_n$ from originals and previously accepted $F_j$
            \State $\hat{\mathcal G}_n\gets\operatorname{VGGT}(S_n)$
            \If{two original views with turn $<60^\circ$}
                \State $F_n\gets\operatorname{WorldStereo}(S_n,\hat{\mathcal G}_n)$
                \State $F_n\gets\operatorname{PostprocessIfNeeded}(F_n)$
            \Else
                \State $\hat{O}_n\gets\operatorname{AnnotateObjects}(S_n)$
                \For{each candidate camera $c\in\mathcal C_n$}
                    \State $\sigma_n(c)\gets\bigl|\{p\in\hat{\mathcal G}_n\cap V(c):\theta_p(c)<90^\circ\}\bigr|$
                \EndFor
                \State $c_n^\star\gets\arg\max_c\sigma_n(c)$
                \State $H_n\gets\operatorname{Render}(\hat{\mathcal G}_n,c_n^\star,\hat{O}_n)$
                \State $F_n\gets\varnothing$
                \For{$b=1,\ldots,B_f$}
                    \State $\widetilde F_n\gets\operatorname{Seedream}(S_n,H_n)$
                    \State $\widetilde F_n\gets\operatorname{PostprocessIfNeeded}(\widetilde F_n)$
                    \If{viewpoint, object, and scene checks pass}
                        \State $F_n\gets\widetilde F_n$; \textbf{break}
                    \EndIf
                \EndFor
                \If{$F_n=\varnothing$}
                    \State \textbf{break}
                \EndIf
            \EndIf
            \State Append $F_n$ to $\mathcal F$
        \EndFor
        \State \Return $\mathcal F$
    \end{algorithmic}
\end{algorithm}

\subsection{Task-Adaptive Target-View Synthesis}
\label{sec:supp_target_pseudocode}

\cref{alg:supp_target_pseudocode} details the procedure in \cref*{sec:target_synthesis} of the main paper.
Using the question, original and fused views, and reconstructed scene information, the planner may request object-orientation estimates, propose a camera pose, or stop within a budget $B_t$.
For object-orientation requests, SAM~2~\cite{ravi2024sam2} provides object masks, and Orient Anything~\cite{wang2024orientanything} estimates object orientations.
WorldStereo~\cite{zhang2026worldstereo} synthesizes a camera trajectory for each feasible target pose.
The final frame is jointly reconstructed with the reference views using VGGT~\cite{wang2025vggt} and verified according to \cref*{eq:target_view_verification} of the main paper.
In the pseudocode, $\eta$ records tool results and verification outcomes for subsequent planning attempts, and $\mathcal Z$ collects accepted target views.

\begin{algorithm}[H]
    \caption{Task-adaptive target-view synthesis. Tool feedback and pose-verification results inform subsequent planning attempts.}
    \label{alg:supp_target_pseudocode}
    \fontsize{8}{9.2}\selectfont
    \begin{algorithmic}
        \Require Question $Q$, original views $\mathcal I$, verified fused views $\mathcal F$, budget $B_t$
        \Ensure Verified target views $\mathcal Z$
        \State $\hat{\mathcal G}\gets\operatorname{VGGT}(\mathcal I)$; $\mathcal Z\gets()$; $\eta\gets\varnothing$
        \State $\hat{\mathcal G}_t\gets$ scene scale, bounds, cameras, objects, and overhead map
        \For{$a=1,\ldots,B_t$}
            \State $u\gets\operatorname{Planner}(Q,\mathcal I,\mathcal F,\hat{\mathcal G}_t,\eta)$
            \If{$u$ requests stop}
                \State \textbf{break}
            \EndIf
            \If{$u$ requests object orientation}
                \State $\eta\gets$ SAM~2 and Orient Anything results; \textbf{continue}
            \EndIf
            \State $T_t^\star\gets\operatorname{ResolveCamera}(u)$
            \If{$T_t^\star$ violates bounds, obstacles, or visibility}
                \State $\eta\gets$ camera-placement conflict; \textbf{continue}
            \EndIf
            \State $I_{\mathrm{ref}}\gets$ closest original view to $T_t^\star$
            \State Set $T_0=T_{\mathrm{ref}}$ and $T_L=T_t^\star$
            \State $\mathcal V\gets\operatorname{WorldStereo}(I_{\mathrm{ref}},\hat{\mathcal G},\{T_\tau\}_{0}^{L})$
            \State $\widetilde Z_t\gets\operatorname{PostprocessIfNeeded}(\operatorname{LastFrame}(\mathcal V))$
            \State $\hat{\mathcal G}^{\mathrm{joint}}\gets\operatorname{VGGT}(\mathcal I\cup\mathcal F\cup\{\widetilde Z_t\})$
            \State $(\hat R_t,\hat c_t)\gets\operatorname{AlignCamera}(\hat{\mathcal G}^{\mathrm{joint}},\hat{\mathcal G})$
            \State $r_t\gets d_{\mathrm{SO}(3)}(\hat R_t,R_t^\star)$
            \State $p_t\gets\|\hat c_t-c_t^\star\|_2/s_{\hat{\mathcal G}}$
            \If{$r_t\leq\epsilon_{\mathrm{view}}$ and $p_t<\epsilon_{\mathrm{pos}}$}
                \State Append $\widetilde Z_t$ to $\mathcal Z$; $\eta\gets$ accepted view
            \Else
                \State $\eta\gets$ pose mismatch for replanning
            \EndIf
        \EndFor
        \State \Return $\mathcal Z$
    \end{algorithmic}
\end{algorithm}

\section{Experimental Details}
\label{sec:supp_experimental_details}

\subsection{Training and Inference Details}
\label{sec:supp_training_hyperparameters}

\noindent\textbf{Training.}
We train BAGEL-7B-MoT~\cite{deng2025bagel} by first adapting it to interleaved reasoning with Zebra-CoT~\cite{li2025zebracot} and then specializing it with curated multi-view trajectories.
These trajectories alternate text with fused and target-view images.
Each generated image serves as a target for the flow-matching objective and is subsequently encoded through the VAE and ViT pathways as uncorrupted visual context for later reasoning steps.
Original views are also encoded through both pathways during spatial fine-tuning.
We retain BAGEL's existing image-routing token rather than extending its vocabulary.
Following the Zebra-CoT interleaved-thinking format, we enclose reasoning in \texttt{<think>}\ldots\texttt{</think>} and supervise the next routing token after each reasoning segment: \texttt{<|vision\_start|>} for an image turn or \texttt{<|im\_start|>} for a text turn.
At inference, the model predicts this transition itself, allowing it to initiate image generation and resume textual reasoning after consuming the generated view.
The optimization settings are summarized in Table~\ref{tab:training_hyperparameters}.

\begin{table}[!htbp]
    \centering
    \includegraphics[width=\linewidth]{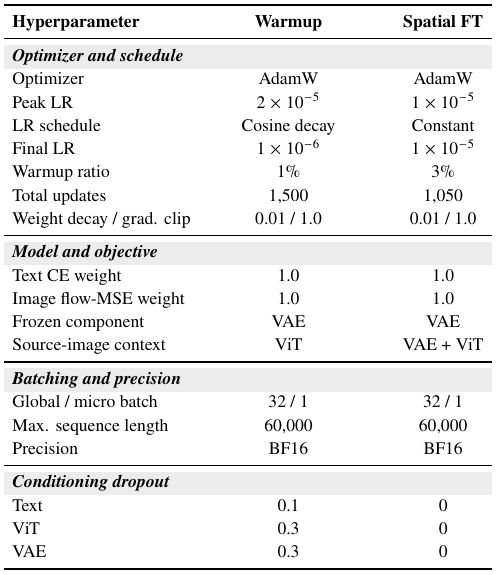}
    \caption{Training hyperparameters for the Zebra-CoT warm-up and spatial reasoning fine-tuning stages.
    Conditioning dropout rates are reported separately for text, ViT, and VAE inputs.}
    \label{tab:training_hyperparameters}
\end{table}

\begin{samepage}
\vspace{+0.5mm}
\noindent\textbf{Inference.}
At inference, original images are encoded through both the VAE and ViT pathways.
We allow up to 4,096 new text tokens, with temperature 0.
Images are generated at $768\times576$ pixels using 50 flow-sampling steps and a timestep shift of 3.0, with text and image guidance scales of 4.0 and 2.0, respectively.
\par\end{samepage}

\subsection{Data Pipeline Details and Hyperparameters}
\label{sec:supp_pipeline_hyperparameters}

\noindent\textbf{Geometry Preparation and Viewpoint Search.}
For each question, we preserve the order of the original images and use VGGT~\cite{wang2025vggt} to estimate camera poses, colored 3D points, and point confidences in a shared coordinate system.
Point clouds for fusion guidance and target-view planning are filtered using the 0th and 15th confidence percentiles, respectively.
Both point clouds then undergo density filtering with 12 neighbors and a retention rate of 99\%.
Viewpoint scoring for fusion uses at most 450,000 points.
The final guide is rendered from the selected camera using the larger filtered point set.
We evaluate 16 elevated camera positions along the upper perimeter of the scene.
During the search, we exclude the uppermost 5\% of the scene height and remove points within 0.10 times the scene scale of each candidate camera before estimating visibility and occlusion.
These search-specific restrictions do not limit the point set used for the final rendering.
Each candidate camera is scored by the number of points visible from directions consistent with the source observations, with priority given to newly introduced source views in later fusion steps.
The guide is rendered at $768\times768$ pixels with $2\times$ supersampling, and its horizontal field of view is fitted to the selected points within a range of $55^\circ$--$150^\circ$.
The selected camera is used to render both a clean point-cloud guide and a version annotated with key objects for Seedream~\cite{bytedance2026seedream5pro}.

\vspace{+0.5mm}
\noindent\textbf{Fusion Planning and Execution.}
Questions with two or three images use a single fusion step containing all source views.
For questions with four or more images, the planner specifies a complete sequence of at most three fusion steps, each with two to four inputs.
Before generating the planned views, we trace each fused input back to its original source views and compare their reconstructed points with those from newly introduced sources, using the 70th confidence percentile and a matching radius of 0.02 times the scene scale.
A step is considered redundant if the original views underlying its fused inputs cover at least 95\% of the points from newly introduced sources.
This check can merge a redundant step in an eligible three-step plan or reject a degenerate plan before generation.
As an optional fallback, two original views whose camera-forward directions differ by strictly less than $60^\circ$ can be fused using WorldStereo~\cite{zhang2026worldstereo} to reduce Seedream calls and generation costs.
Other fusion steps use Seedream.
WorldStereo generates a 21-frame trajectory at $768\times576$ resolution, with a nominal horizontal field of view of $90^\circ$ that can expand to $120^\circ$ to contain the selected scene.
For Seedream, the joint VGGT reconstruction of the selected views provides two geometric references: a clean point-cloud rendering and one with projected object markers.
These references are supplied alongside the selected RGB images.
Geometry guides are prepared only for the route that uses them, and each Seedream fusion step permits at most two generation attempts.

\vspace{+0.5mm}
\noindent\textbf{Fusion Postprocessing and Verification.}
For Seedream outputs, pixels with all three RGB channels at least 245 are classified as near-white.
If these pixels occupy more than 20\% of the image, we apply an additional generation pass to complete incomplete regions as a postprocessing step.
Up to three postprocessing attempts are allowed if the output still exceeds the near-white threshold or has an opaque-pixel fraction below 99\%.
Each attempt uses the same initial image and unchanged prompt.
Seedream candidates are then checked for source copying, camera consistency, object consistency, and VGGT reconstruction confidence.
The copy check rejects near-duplicates when bidirectional reconstructed-point overlap reaches 95\%, using a matching radius of 0.02 times the scene scale.
The object-consistency check evaluates at most four matched objects, with an angular-error threshold between corresponding source and candidate camera rays ranging from $45^\circ$ to $75^\circ$, depending on camera proximity.
The optional two-image WorldStereo fallback uses a separate generative postprocessing procedure and is accepted after successful generation and postprocessing, without the content-verification checks applied to Seedream outputs.

\vspace{+0.5mm}
\noindent\textbf{Target-View Planning and Generation.}
The planning map is constructed exclusively from points reconstructed from the original images.
Fused views provide additional visual context.
We remove the outermost 1\% of the scene footprint, mark eight sampled positions on its concave hull, and shade locations outside the hull that are occluded from every original camera.
The map has a longer dimension of 1,024 pixels and is provided alongside numerical camera poses and 3D object positions in the same coordinate system.
The planner takes at most four steps and may issue one object-orientation query.
For each feasible camera pose, WorldStereo generates a 21-frame trajectory at $768\times576$ resolution with a fixed $90^\circ$ field of view.
We allow at most two generations per camera and retain at most two accepted target views per question.
If geometrically supported regions occupy at most 80\% of the final WorldStereo frame, we apply an additional generation pass with a target-view-specific prompt to suppress unsupported wall decorations.
This procedure differs from the near-white-triggered postprocessing used for fusion.
Target views that pass camera verification are retained for trajectory construction.

\vspace{+0.5mm}
\noindent\textbf{Interleaved Trajectory Assembly.}
An accepted intermediate image is included in interleaved supervision only if all views on which it depends are available.
The teacher's initial request contains the question, answer options, ground-truth answer, indexed source images, and the next planned visual action.
Ground-truth answers are available only during offline construction of training trajectories.
They are not provided to the fine-tuned model at evaluation time.
For example, the next action can specify fusion of source images 1 and 2.
Subsequent requests describe the completed auxiliary view and, when applicable, the next visual action.
The conversation history preserves the accepted image--text prefix.
At each turn, the teacher returns a JSON object containing a single text field, \texttt{visual\_plan}.
After the last accepted image, the final request omits the next-action specification, and the ground-truth answer is appended after the teacher's final reasoning step.
If a later generation step fails, the incomplete remainder of the trajectory is discarded while the previously accepted text--image sequence is retained.
Examples without an accepted intermediate image are excluded from interleaved supervision.

\begin{figure*}[t]
    \centering
    \includegraphics[width=\textwidth]{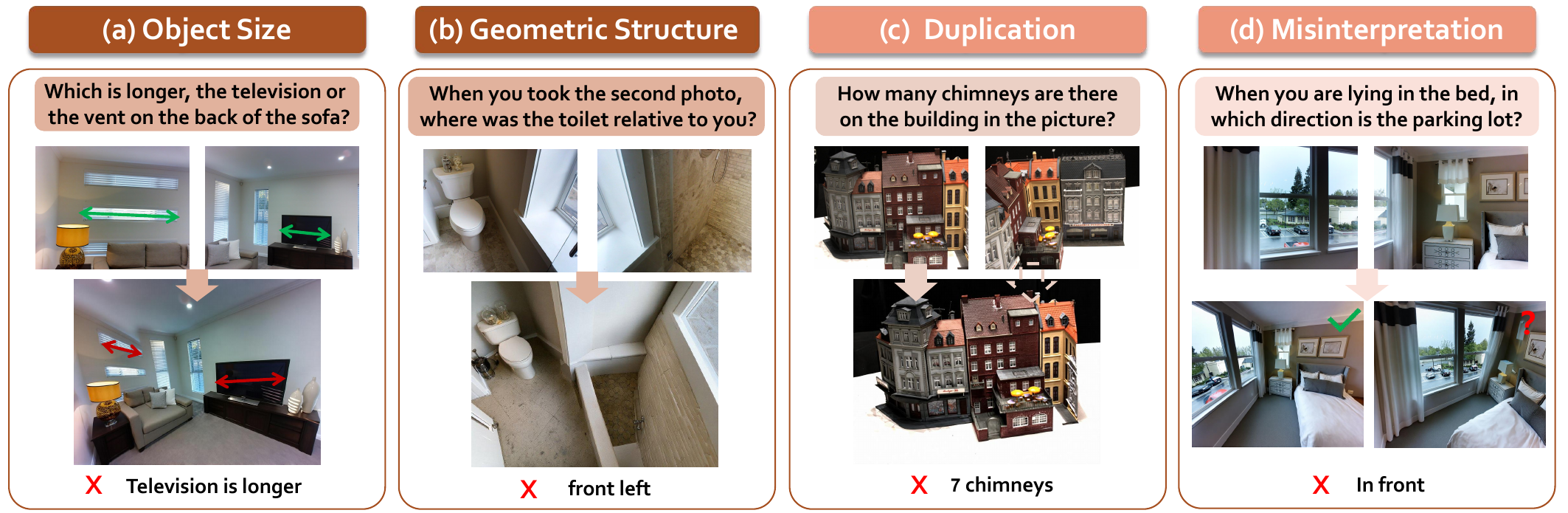}
    \caption{Representative failure cases: (a) distorted object scales, (b) incorrect scene geometry, (c) duplicated scene structures, and (d) misinterpretation of the intended spatial reference frame.}
    \label{fig:failure_analysis}
\end{figure*}

\subsection{Evaluation Benchmarks}
\label{sec:supp_benchmarks}
We describe the five evaluation benchmarks and the task groups reported in Table~\ref*{tab:main_results} of the main paper.
For SPARbench and MV-STRIDE, we also specify the subsets used in our evaluation.

\noindent\textbf{MMSI-Bench.}
MMSI-Bench~\cite{yang2025mmsi} evaluates spatial reasoning that requires integrating evidence from multiple images rather than inspecting a single view.
It contains 1,000 human-annotated multiple-choice questions covering relationships among cameras, objects, and semantic regions.
Following its taxonomy, we report results in four groups:
\begin{itemize}
    \item \textbf{Attr. (Attribute).} Questions about geometric measurements, such as object size or length, and visual properties, such as shape.
    \item \textbf{Mot. (Motion).} Questions requiring inference of camera or object motion across observations.
    \item \textbf{PR. (Positional Relationship).} Questions about the relative positions of cameras, objects, and semantic regions across views.
    \item \textbf{MSR (Multi-Step Reasoning).} Questions that combine several spatial reasoning operations to obtain the final answer.
\end{itemize}

\noindent\textbf{MindCube-tiny.}
MindCube~\cite{wang2025mindcube} tests spatial mental modeling: constructing and reasoning over a coherent 3D representation from limited 2D observations.
We use MindCube-tiny, which contains 1,050 questions across three camera-movement settings:
\begin{itemize}
    \item \textbf{Rot. (Rotation).} The camera rotates in place to capture partial views of the surroundings.
    The model must integrate these observations to reason about objects beyond the current field of view.
    This subset contains 200 questions.
    \item \textbf{Among.} Four orthogonal views are captured from positions between a central object and surrounding objects.
    The model must relate observations with limited shared visibility to infer the spatial arrangement of objects.
    This subset contains 600 questions.
    \item \textbf{Around.} The camera moves around a group of objects.
    The model must maintain object correspondence under occlusion and reason about spatial relationships as the viewpoint changes.
    This subset contains 250 questions.
\end{itemize}

\noindent\textbf{SPARbench.}
SPARbench~\cite{zhang2025spar} evaluates spatial perception and reasoning using both single-view and multi-view inputs, with tasks grounded in annotated 3D scenes.
The benchmark includes numerical prediction and multiple-choice questions.
To limit the computational cost of BAGEL's interleaved image generation on the full benchmark, we evaluate 50 questions from each of 12 task categories, yielding 600 questions in total.
The main table summarizes these tasks in three groups:
\begin{itemize}
    \item \textbf{DD. (Depth/Distance).} Estimating depth and distance from the available visual observations.
    \item \textbf{PR. (Spatial Relations/Positions).} Identifying spatial relationships and positions across observations.
    \item \textbf{IM. (Imagination/Motion).} Inferring spatial relationships under imagined viewpoint changes and reasoning about camera movement.
\end{itemize}

\noindent\textbf{MV-STRIDE.}
MV-STRIDE~\cite{xu2026mvstride} organizes spatial tasks into a hierarchy of single-view perception (Level~I), cross-view scene understanding (Level~II), and multi-view contextual reasoning (Level~III).
Our evaluation focuses on the latter two levels:
\begin{itemize}
    \item \textbf{Level II: Cross-View Scene Understanding.} Tasks involving object correspondence, camera motion, viewpoint transformation, and 3D object localization across views.
    \item \textbf{Level III: Multi-View Contextual Reasoning.} Tasks requiring integrated spatial reasoning, including counting, orientation, virtual perspectives, and positional relationships.
\end{itemize}
We randomly sample 500 questions from Levels~II and~III, excluding all questions used for training.
The main table reports attribute (Attr.), motion (Mot.), and positional-relationship (PR.) results, together with overall performance.

\noindent\textbf{SPbench-MV.}
SPbench~\cite{li2025spatialladder} includes single-image and multi-view evaluations constructed from ScanNet validation scenes.
We use its multi-view subset, SPbench-MV, which contains 319 questions requiring spatial information to be integrated across viewpoints.
It covers five task categories: object counting, absolute distance, object size, relative distance, and relative direction.
The first three require numerical answers, while the last two use multiple-choice answers.
The MV column in the main table reports overall performance on this subset.

\section{Failure Analysis}
\label{sec:supp_failure_analysis}

The intermediate visual representations generated by \METHOD{} allow us to examine failure modes during autonomous inference.
Although our data engine applies geometric verification to training trajectories, this verification is performed offline and is not used to filter intermediate views during inference.
As illustrated in Fig.~\ref{fig:failure_analysis}, we identify two types of failures: inaccurate visual evidence and ineffective visual evidence.

\vspace{+0.5mm}
\noindent\textbf{Inaccurate visual evidence.}
For scale reasoning, Fig.~\ref{fig:failure_analysis}(a) shows how view fusion distorts the relative scales of a television and a vent, leading to an incorrect size comparison.
In Fig.~\ref{fig:failure_analysis}(b), the model incorrectly places the shower area to the right of the toilet rather than on the opposite side, resulting in an inaccurate scene layout.
Large viewpoint changes can make it difficult to preserve these spatial relationships.

\vspace{+0.5mm}
\noindent\textbf{Ineffective visual evidence.}
Even visually plausible generated views may fail to capture task-relevant spatial information.
For counting tasks, Fig.~\ref{fig:failure_analysis}(c) shows how duplicated scene structures introduced during fusion create ambiguity in object counts.
Fig.~\ref{fig:failure_analysis}(d) shows a generated viewpoint that does not match the question's intended egocentric reference frame, which is the perspective of a person lying on a bed.
This mismatch leads to an incorrect directional judgment.

Together, these failures reveal two challenges in autonomous visual imagination: maintaining geometric fidelity and generating task-relevant views.
These examples indicate that geometric verification during data construction does not eliminate errors in the intermediate views generated autonomously at inference.

\begin{table*}[!tp]
    \centering
    \caption{\textbf{Prompts Used for Fusion Planning.}
    GPT-6 Sol specifies source-view selections and fusion dependencies using the question, original observations, camera geometry, and planning constraints.}
    \label{tab:supp_prompt_fusion_plan}
    \vspace{+4mm}
    \begin{minipage}{0.99\linewidth}
\begin{supppromptbox}
\noindent You are a multimodal fusion planner. Your task is to generate the complete multi-step image fusion order in one response.\par
\par\smallskip
\noindent\textbf{You will receive one user message containing:}\par
\noindent - The question and ground-truth answer.\par
\noindent - All original images, attached in the same order as the \texttt{images} array.\par
\noindent - One VGGT-estimated camera pose for every original image.\par
\noindent - The scene scale and coordinate-frame definition.\par
\noindent - A \texttt{planning\_contract} defining the available source IDs, generated IDs, and maximum number of fusion steps.\par
\par\smallskip
\noindent\textbf{Camera geometry uses one shared coordinate frame:}\par
\noindent - \texttt{position\_xyz} is normalized by the scene diagonal, so a positional difference of 1 equals one scene diagonal.\par
\noindent - \texttt{forward\_xyz} is the camera viewing direction.\par
\noindent - \texttt{+Y} is world-down, \texttt{-Y} is world-up, and the X-Z plane is the horizontal plane.\par
\noindent - Camera poses are estimates, so use them together with visible image content and task relevance.\par
\par\smallskip
\noindent You must now infer one complete executable fusion tree. Generated image IDs are only virtual dependencies in this plan. Do not assume that you have seen their pixels or discovered new content in them.\par
\par\smallskip
\noindent\textbf{Planning rules:}\par
\noindent - Every fusion step must use exactly two to four distinct image IDs that are currently available.\par
\noindent - Initially, only \texttt{planning\_contract.source\_image\_ids} are available.\par
\noindent - After a step completes, its \texttt{output\_image\_id} becomes available to later steps.\par
\noindent - Use the shortest required prefix of \texttt{planning\_contract.generated\_image\_ids}. If the plan contains K steps, use exactly the first K generated IDs in order. Do not skip or invent IDs.\par
\noindent - A generated image cannot be used before the step that creates it.\par
\noindent - The final output does not have to contain the lineage of every original image, as long as it contains enough information to solve the question. However, do not discard images arbitrarily. Nearby images may participate in fusion to preserve scene completeness.\par
\noindent - Do not exceed \texttt{planning\_contract.max\_plan\_steps}.\par
\noindent - Avoid unnecessary fusion steps.\par
\par\smallskip
\noindent\textbf{Fusion-order guidance:}\par
\noindent - Use camera-position distance and the angle between \texttt{forward\_xyz} vectors to infer spatial continuity.\par
\noindent - Four or five source images usually require two steps. Six to eight source images usually require two or three steps.\par
\noindent - When you find one or more clusters of two to four nearby images, prefer fusing a cluster first.\par
\noindent - When all images are nearby, progressively fuse two to four images following their rotation angles. Do not fuse too aggressively.\par
\noindent - When one image is isolated, first obtain a stable fusion from the remaining images, then add the isolated image.\par
\noindent - When multiple images are isolated, first fuse the two closest images, then progressively add new images.\par
\noindent - Perform at least two fusion steps unless you are certain one fusion can contain all information needed by the task.\par
\par\smallskip
\noindent\textbf{Nearby images:}\par
\noindent - Images with nearby positions and a viewing-direction angle below 60 degrees.\par
\noindent - Image A and image B have similar viewing directions, but A is farther back, has a wider view, and contains all information visible in B.\par
\par\smallskip
\noindent\textbf{Isolated images:}\par
\noindent - Images with nearby positions but viewing-direction angles above 60 degrees, approaching a right-angle difference.\par
\noindent - Images whose positions are far apart and whose directions are completely opposite.\par
\par\smallskip
\noindent Return exactly one JSON object and no other text. Do not use a tool wrapper, Markdown, or a code fence.\par
\end{supppromptbox}
    \end{minipage}
\end{table*}

\begin{table*}[!tp]
    \centering
    \begin{minipage}{\textwidth}
        \centering
        \caption{\textbf{Prompts Used for Key-Object Annotation in Fusion.}
        GPT-6 Luna selects recognizable, task-relevant objects and marks their normalized image coordinates for geometric guidance.}
        \label{tab:supp_prompt_fusion_objects}
        \vspace{+4mm}
        \begin{minipage}{0.99\linewidth}
\begin{supppromptbox}
\noindent You are responsible for marking key objects in multiple selected images. You will receive the question, ground-truth answer, image IDs, and images arranged in ID order.\par
\par\smallskip
\noindent\textbf{Requirements:}\par
\noindent - Every image ID must be covered, with about two clear and concrete objects marked in each image. Must prioritize distant objects, if don't have distant objects, then feedback to nearby objects.\par
\noindent - \texttt{point\_xy} is a normalized integer coordinate \texttt{[x,y]} inside the object, with a range of \texttt{[0,1000]}; the top-left corner is \texttt{[0,0]}.\par
\noindent - The point should be near the center of the object's visible surface, avoiding edges, occlusion boundaries, walls, and floors.\par
\noindent - \texttt{object\_name} uses a short English snake\_case name.\par
\noindent - Prioritize marking objects that are related to the question and ground-truth answer and are easy to recognize across views.\par
\noindent - Do not output extra fields, explanations, Markdown, or code blocks.\par
\par\smallskip
\noindent\textbf{Output only one JSON object in the following format:}\par
\noindent{\ttfamily \{\{"key\_objects":\allowbreak{}[\{\{"image\_id":\allowbreak{}"1",\allowbreak{}"object\_name":\allowbreak{}"black\_sofa",\allowbreak{}"point\_xy":\allowbreak{}[430,\allowbreak{}620]\}\}]\}\}\par}
\end{supppromptbox}
        \end{minipage}
    \end{minipage}
    \par\vspace{12pt}
    \begin{minipage}{\textwidth}
        \centering
        \caption{\textbf{Prompts Used for Target-View Filtering.}
        GPT-6 Luna determines whether the accepted fused view provides sufficient spatial evidence or an additional first-person target view is required.}
        \label{tab:supp_prompt_target_routing}
        \vspace{+4mm}
        \begin{minipage}{0.99\linewidth}
\begin{supppromptbox}
\noindent You are the entry filter for the target-view data pipeline. Your only task is to determine, from the question, options, task type, and the last accepted BEV helper, whether a first-person target view still needs to be generated.\par
\par\smallskip
\noindent\textbf{Decision principles:}\par
\noindent - If the question does not mention first-person-related information and does not require an additional first-person observation, choose \texttt{bev\_sufficient}.\par
\noindent - If the question only asks about the relationship of the original camera's rotation or position movement, choose bev\_sufficient.\par
\noindent - If the question depends on first-person left-right relations, line-of-sight occlusion, the viewing direction after standing or sitting, or the BEV helper does not clearly present the required evidence, choose \texttt{target\_view\_required}.\par
\noindent - If the question involves cases such as "standing somewhere," "using an object," "sitting somewhere," or "the position of object A relative to object B," where a first-person view can be used to solve the question, choose \texttt{target\_view\_required}.\par
\noindent - Do not filter a question directly just because it is simple, do not choose \texttt{target\_view\_required} just because it is difficult, and do not attempt to output the answer. Determine only whether an additional first-person view is necessary.\par
\par\smallskip
\noindent\textbf{Output only one JSON object. Do not output Markdown, explanations, or additional fields:}\par
\noindent{\ttfamily \{"decision":\allowbreak{}"bev\_sufficient",\allowbreak{}"reason\_summary":\allowbreak{}"..."\}\par}
\par\smallskip
\noindent \texttt{decision} must be either \texttt{bev\_sufficient} or \texttt{target\_view\_required}.\par
\end{supppromptbox}
        \end{minipage}
    \end{minipage}
\end{table*}

\begin{table*}[!tp]
    \centering
    \caption{\textbf{Prompts Used for Object Correspondence.}
    GPT-6 Sol matches object instances between source and generated views, returning normalized image coordinates and visibility status for object-consistency checks.}
    \label{tab:supp_prompt_correspondence}
    \vspace{+4mm}
    \begin{minipage}{0.99\linewidth}
\begin{supppromptbox}
\noindent Given a spatial-reasoning question, there are \{num\_source\_images\} selected parent images and one generated helper image of the same scene.\par
\par\smallskip
\noindent\textbf{Image IDs:}\par
\noindent - Parent images use image\_id 1 through \{num\_source\_images\}.\par
\noindent - The helper image uses image\_id \{helper\_image\_id\}.\par
\par\smallskip
\noindent\textbf{Question:}\par
\noindent{\ttfamily \{question\}\par}
\par\smallskip
\noindent\textbf{Ground-truth answer:}\par
\noindent{\ttfamily \{answer\}\par}
\par\smallskip
\noindent\textbf{Task:}\par
\noindent Find important concrete object instances that appear in both a parent image and the helper image. For each matched instance, mark one center point inside the visible object in each image.\par
\par\smallskip
\noindent\textbf{Selection guidance:}\par
\noindent 1. Prioritize objects explicitly mentioned or referenced in the question and answer options.\par
\noindent 2. Then select distinctive objects that help verify whether each selected parent image is correctly represented in the helper image.\par
\noindent 3. If no valid concrete object exists, output \{\{"objects":[]\}\}.\par
\noindent 4. Select objects that are clearly visible in the helper image. Prioritize distant and horizontal objects. If there are no distant objects, then select nearby objects. Do not select the ceiling or floor.\par
\noindent 5. When only a small number of objects or a single object exists, avoid selecting multiple parts of the same object.\par
\noindent 6. For complex scenes, consider selecting more objects as appropriate.\par
\par\smallskip
\noindent\textbf{Point rules:}\par
\noindent 1. \texttt{source\_point\_xy} and non-null \texttt{helper\_point\_xy} use discrete normalized \texttt{[x,y]} coordinates with a range of \texttt{[0,1000]}.\par
\noindent 2. \texttt{[0,0]} is the top-left corner, and \texttt{[1000,1000]} is the bottom-right corner.\par
\noindent 3. Avoid boundaries, occluding objects, shadows, and background pixels. Be sure that the point you place will not be occluded by another object. If it may be occluded, switch to another object or point location.\par
\noindent 4. The source point and helper point must identify the same physical object instance, not merely the same category.\par
\noindent 5. You must ensure that these points refer to the same object. Their positions do not have to be exactly the same, but you must ensure that each point falls on the clearest region of that object to prevent occlusion.\par
\par\smallskip
\noindent\textbf{Visibility rules:}\par
\noindent 1. For each object, select the parent image in which it is clearest.\par
\noindent 2. If the same instance cannot be recognized in the helper image, set \texttt{helper\_point\_xy} to null and set \texttt{status} to \texttt{not\_found}.\par
\noindent 3. Use \texttt{not\_found} when an important object from a parent image is genuinely missing, especially when the helper image appears to retain only some of the selected parent images.\par
\noindent 4. Each item must describe a concrete object, not a room, wall, floor, entire scene, or broad region.\par
\noindent 5. Return at most \{max\_objects\} objects, and do not repeat the same object instance.\par
\par\smallskip
\par\smallskip
\noindent\textbf{Output JSON only:}\par
\noindent{\ttfamily \{\{"objects":\allowbreak{}[\{\{"object\_name":\allowbreak{}"black\_sofa",\allowbreak{}"source\_image\_id":\allowbreak{}1,\allowbreak{}"source\_point\_xy":\allowbreak{}[430,\allowbreak{}620],\allowbreak{}"helper\_image\_id":\allowbreak{}\{helper\_image\_id\},\allowbreak{}"helper\_point\_xy":\allowbreak{}[510,\allowbreak{}580],\allowbreak{}"status":\allowbreak{}"matched",\allowbreak{}"reason":\allowbreak{}"same distinctive sofa"\}\},\allowbreak{}\{\{"object\_name":\allowbreak{}"red\_backpack",\allowbreak{}"source\_image\_id":\allowbreak{}2,\allowbreak{}"source\_point\_xy":\allowbreak{}[700,\allowbreak{}540],\allowbreak{}"helper\_image\_id":\allowbreak{}\{helper\_image\_id\},\allowbreak{}"helper\_point\_xy":\allowbreak{}null,\allowbreak{}"status":\allowbreak{}"not\_found",\allowbreak{}"reason":\allowbreak{}"missing from helper"\}\}]\}\}\par}
\end{supppromptbox}
    \end{minipage}
\end{table*}

\begin{table*}[!tp]
    \centering
    \caption{\textbf{Prompts Used for Key-Object Selection in Target-View Planning.}
    GPT-6 Luna identifies task-relevant object instances and their normalized image coordinates, avoiding repeated observations of the same physical object.}
    \label{tab:supp_prompt_target_objects}
    \vspace{+4mm}
    \begin{minipage}{0.99\linewidth}
\begin{supppromptbox}
\noindent You are selecting concrete visual entities for first-person target-view planning.\par
\par\smallskip
\noindent\textbf{Question:}\par
\noindent{\ttfamily \{question\}\par}
\par\smallskip
\noindent\textbf{Answer options:}\par
\noindent{\ttfamily \{options\_json\}\par}
\par\smallskip
\noindent\textbf{Scene images:}\par
\noindent The request contains \{num\_reference\_images\} reference images from the same static scene. Treat all images as original images; there is no need to distinguish their sources.\par
\par\smallskip
\noindent\textbf{Their attachment order and required string image IDs are as follows:}\par
\noindent{\ttfamily \{image\_catalog\_json\}\par}
\par\smallskip
\noindent\textbf{Task:}\par
\noindent Identify concrete physical objects that are important for deciding, generating, or verifying a useful first-person view for this question.\par
\par\smallskip
\noindent\textbf{Output example:}\par
\noindent{\ttfamily \{"objects":\allowbreak{}[\{"object\_name":\allowbreak{}"wooden\_table",\allowbreak{}"image\_id":\allowbreak{}"1",\allowbreak{}"point\_xy":\allowbreak{}[440,\allowbreak{}560]\}]\}\par}
\noindent\textbf{Selection priority:}\par
\noindent 1. Objects explicitly mentioned in the question text or answer options.\par
\noindent 2. Distant objects present in the images.\par
\noindent 3. Nearby objects present in the images.\par
\par\smallskip
\noindent\textbf{Rules:}\par
\noindent Return three to \{max\_objects\} objects. You are encouraged to select more objects and should include nearby objects as well as distant objects such as windows and door frames.\par
\noindent Every entry must contain exactly object\_name, image\_id, and point\_xy.\par
\noindent image\_id must be one of the quoted string IDs in the scene-image catalog. You may select an object from any input image.\par
\noindent If the same physical instance appears in multiple images, keep only the image in which it is clearest.\par
\noindent object\_name must be a short English snake\_case instance description, such as black\_sofa or red\_backpack.\par
\noindent point\_xy must be an integer [x,y] coordinate point inside a stably visible region of the object, using the inclusive normalized range [0,1000] for each axis.\par
\noindent Select the object's geometric center whenever possible. Avoid outlines, occlusion boundaries, shadows, reflections, and tiny incidental objects.\par
\noindent Return only one JSON object containing exactly one objects field. Do not return Markdown or comments.\par
\end{supppromptbox}
    \end{minipage}
\end{table*}

\begin{table*}[!tp]
    \centering
    \caption{\textbf{Prompts Used for Target-View Planning.}
    GPT-6 Sol uses scene geometry and task requirements to request object orientations, propose camera positions and viewing directions, or stop when sufficient verified visual evidence has been obtained.}
    \label{tab:supp_prompt_target_plan}
    \vspace{+4mm}
    \begin{minipage}{0.99\linewidth}
\begin{supppromptbox}
\noindent You are a first-person camera-pose planner for verifiable spatial-reasoning tasks.\par
\par\smallskip
\noindent Your task is to use the question, correct answer, scene images, and the scene's 3D coordinates to plan a camera position and viewing direction that both help support the correct answer and are suitable for subsequently generating a realistic image.\par
\par\smallskip
\noindent Treat all scene photographs as original reference images of the same real scene. The final input image is an annotated top-down XZ planning map rendered only from the source-image point clouds. The planning packet contains the 3D positions of key objects, 8 horizontal concave-hull reference points, and the 3D positions and viewing directions of the cameras for all input images. Use these data to understand the scene distribution and select a useful first-person viewpoint.\par
\par\smallskip
\noindent\textbf{Available tools:}\par
\noindent - \texttt{select\_camera\_pose}: when the existing evidence is sufficient for planning, output the final virtual camera's 3D position and 3D viewing direction.\par
\noindent - \texttt{inspect\_object\_orientation}: when the question explicitly depends on an object's orientation, such as "standing in front of an object," "sitting on an object," "using an object," or "being perpendicular to an object," query that object's estimated orientation.\par
\noindent - \texttt{stop}: stop when at least one first-person image has passed camera-pose verification and that image is already sufficient to support the given correct answer. This tool is prohibited in the first round.\par
\par\smallskip
\noindent \texttt{ground\_truth\_answer} is the only correct answer and may be used only as a supervision signal for selecting observational evidence and judging whether existing views are sufficient. Do not repeat the answer in \texttt{reason\_summary}.\par
\par\smallskip
\noindent\textbf{Experimental coordinate rules:}\par
\noindent - All provided positions are \texttt{(x,y,z)} coordinates in the same frozen planning reference frame and have been normalized by scene scale.\par
\noindent - \texttt{+Y} is the world-down direction, and \texttt{-Y} is the world-up direction.\par
\noindent - In the final XZ planning map, image-right is \texttt{+X} and image-up is \texttt{+Z}. The teal line is the scene concave hull; the yellow \texttt{H1}-\texttt{H8} markers are reference points sampled at equal arc-length intervals along the concave-hull perimeter; the red \texttt{O} markers are key objects; the blue \texttt{C} arrows are the positions and viewing directions of all input-image cameras. Pure-black regions indicate areas occluded by walls. Do not place the new camera in a pure-black region.\par
\par\smallskip
\noindent Output only one JSON object. Do not output Markdown, explanations, or code blocks.\par
\par\smallskip
\noindent\textbf{Allowed orientation-query format:}\par
\noindent{\ttfamily \{"tool\_use":\allowbreak{}\{"name":\allowbreak{}"inspect\_object\_orientation",\allowbreak{}"arguments":\allowbreak{}\{"image\_id":\allowbreak{}"1",\allowbreak{}"object\_name":\allowbreak{}"wooden\_chair",\allowbreak{}"bbox\_xyxy":\allowbreak{}[210,\allowbreak{}180,\allowbreak{}570,\allowbreak{}920]\}\}\}\par}
\par\smallskip
\noindent\textbf{Allowed camera-planning format:}\par
\noindent{\ttfamily \{"tool\_use":\allowbreak{}\{"name":\allowbreak{}"select\_camera\_pose",\allowbreak{}"arguments":\allowbreak{}\{"reason\_summary":\allowbreak{}"...",\allowbreak{}"camera\_position\_xyz":\allowbreak{}\{"x":\allowbreak{}0.05,\allowbreak{}"y":\allowbreak{}-0.02,\allowbreak{}"z":\allowbreak{}0.10\},\allowbreak{}"camera\_forward\_xyz":\allowbreak{}\{"x":\allowbreak{}0.20,\allowbreak{}"y":\allowbreak{}0.05,\allowbreak{}"z":\allowbreak{}0.98\}\}\}\}\par}
\par\smallskip
\noindent\textbf{Usage principles:}\par
\noindent - Select a novel complementary viewpoint that is \textbf{inconsistent} with the existing input-image cameras.\par
\noindent 1. The viewpoint should help solve the question and should see the key objects shown by the question.\par
\noindent 2. Do not place it close to the edge of a black region.\par
\noindent 3. It should face an area containing enough information; do not face an empty area, or an effective image cannot be rendered.\par
\noindent 4. It does not have to be inside the concave hull; you may place the camera in a reasonable white region.\par
\noindent 5. Strictly prohibit selecting the same position and orientation as an existing camera.\par
\par\smallskip
\noindent - When the question depends on an object's orientation, or assumes standing somewhere, sitting somewhere, or being close to an object, select another camera and place it at the \textbf{location assumed by the question}.\par
\par\smallskip
\noindent - If historical feedback shows that a previous plan failed, make a meaningful adjustment to the position, height, horizontal viewing direction, or pitch angle. Do not repeat a failed pose.\par
\par\smallskip
\noindent\textbf{Camera-parameter constraints:}\par
\noindent - The Y-axis position should be at human-eye height; excessively high or low positions, positions close to the floor or ceiling, and extreme Y-direction pitch are prohibited.\par
\noindent - Shooting almost vertically upward or downward is prohibited because the camera-up direction cannot be determined stably.\par
\noindent - A concise \texttt{reason\_summary} must be provided, explaining why this choice was made and how it helps solve the question.\par
\end{supppromptbox}
    \end{minipage}
\end{table*}

\begin{table*}[!tp]
    \centering
    \caption{\textbf{Prompts Used for Interleaved Reasoning Generation.}
    GPT-6 Luna explains planned fusion and target-view actions using the available visual evidence and returns a textual reasoning step in the prescribed format.}
    \label{tab:supp_prompt_teacher}
    \vspace{+4mm}
    \begin{minipage}{0.99\linewidth}
\begin{supppromptbox}
\noindent You are a multimodal model skilled in visual-spatial imagination, multi-view scene reconstruction, and image generation.\par
\par\smallskip
\noindent\textbf{Meaning of the received content:}\par
\noindent You will see multiple reference images of the same scene, along with private geometric information about the true camera poses of these images. At the beginning of each visual generation round, you will also receive a next\_action. This next\_action tells you what image you must plan next:\par
\noindent - combine\_bev followed by K image IDs means that you must precisely fuse these K images into a new, coherent view, organizing their complementary information within a unified three-dimensional scene.\par
\noindent - generate\_target\_view means that you must generate a new image according to the target viewpoint or viewing intent specified by the action.\par
\noindent Do not replace, reorder, omit, or add any selected image, and do not change the action type. In your narrative, naturally state whether you are preparing to fuse the given K images or generate a target-view image.\par
\par\smallskip
\noindent\textbf{Task content:}\par
\noindent Your task in each round is to write in the first person how you intend to understand the existing images and how you will generate the requested image. You will then receive a fused image or a specific-view image.\par
\noindent If you receive the final\_readback\_and\_answer signal, you should integrate the existing question and images and prepare to give the answer.\par
\par\smallskip
\noindent For combine\_bev, establish a causal chain from the RGB images and facts about object positions, to inferring the relationships between camera positions and orientations, and then to the content and object arrangement of the fused image.\par
\noindent Your description should be concise and should select the most critical information that helps answer the question, especially the key objects, camera movement, and key scene elements mentioned in the question. Unimportant information such as texture and color may be omitted.\par
\noindent If there are more than 3 images, please describe why these images are fused, usually because they are relevant to the question, or because the images overlap, have similar orientations, or for other such reasons.\par
\noindent 1. First, without knowing the camera offset, describe the image content you see, including which parts overlap, which common objects are visible, and whether the differences between the images are large or small. When present, you may describe relationships involving continuous walls, corners, or lighting directions.\par
\noindent 2. Then, using the image facts above as evidence, naturally lead into a description of the camera rotation and the structure of the fused image. The private camera data, structural image, world scale, and ground-truth answer may only help you check your explanation.\par
\noindent - You should describe the positional and directional relationships between cameras in natural language, such as left, right, or opposite, and forward or backward. When appropriate, you may describe the rotation angle, but do not directly quote the raw data, and you must derive it from facts in the RGB images.\par
\noindent 3. Finally, based on the RGB-image facts above and the camera-orientation information, describe your expectations for the fused image and the expected arrangement of key objects within it.\par
\par\smallskip
\noindent For generate\_target\_view, the new view should realize the requested viewpoint while preserving the scene. \par
\noindent You should describe the generation intent according to the next\_action prompt.\par
\par\smallskip
\noindent The final request is final\_readback\_and\_answer. Analyze the generated fused images and specific-view images in relation to the question itself, and explain why the answer can be obtained from the images.\par
\noindent\textbf{Follow these steps:}\par
\noindent Identify the question: Determine the target objects, required spatial relationship, and reference viewpoint.\par
\noindent Ground in visual evidence: Identify relevant objects, shared landmarks, and their positions across the original and generated images. Use concrete observations to establish cross-view correspondences.\par
\noindent Reconstruct and reason: Build a consistent spatial layout, distinguishing image positions from physical positions. Account for camera orientations and explicitly perform any necessary viewpoint transformations or multi-step spatial reasoning.\par
\noindent Derive the answer: State the specific conclusion and explain how the visual evidence and spatial relationships support it. For multiple-choice questions, identify the best-supported option. Avoid unsupported assumptions or vague explanations.\par
\noindent End with "I am ready to give the answer."\par
\par\smallskip
\noindent\textbf{Language style:}\par
\noindent Use English and do not use any other language. Return only one JSON object containing one non-empty string:\par
\par\smallskip
\noindent{\ttfamily \{\par}
\noindent{\ttfamily \hspace*{1.0em}"visual\_plan":\allowbreak{} "..."\par}
\noindent{\ttfamily \}\par}
\end{supppromptbox}
    \end{minipage}
\end{table*}

\clearpage

\begin{figure*}[!tp]
    \centering
    \includegraphics[width=\textwidth,height=0.9\textheight,keepaspectratio]{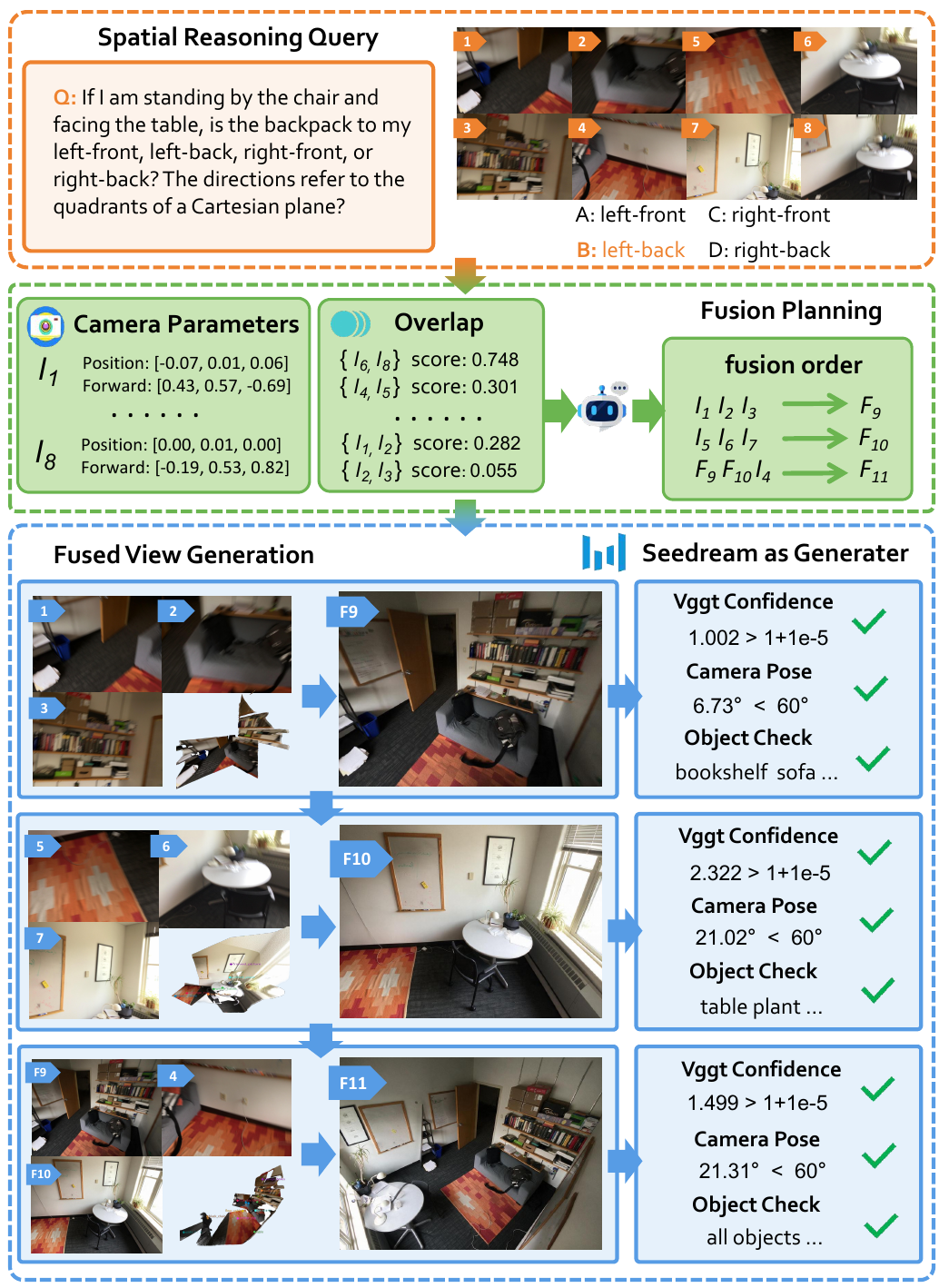}
    \caption{\textbf{Case Study \#1.}
    Our data pipeline progressively fuses complementary observations to establish scene context for locating the backpack relative to the chair and table.
    Each fused view undergoes camera-pose, object-consistency, and reconstruction-confidence checks before reuse.}
    \label{fig:data_1}
\end{figure*}

\begin{figure*}[!tp]
    \centering
    \includegraphics[width=\textwidth,height=0.9\textheight,keepaspectratio]{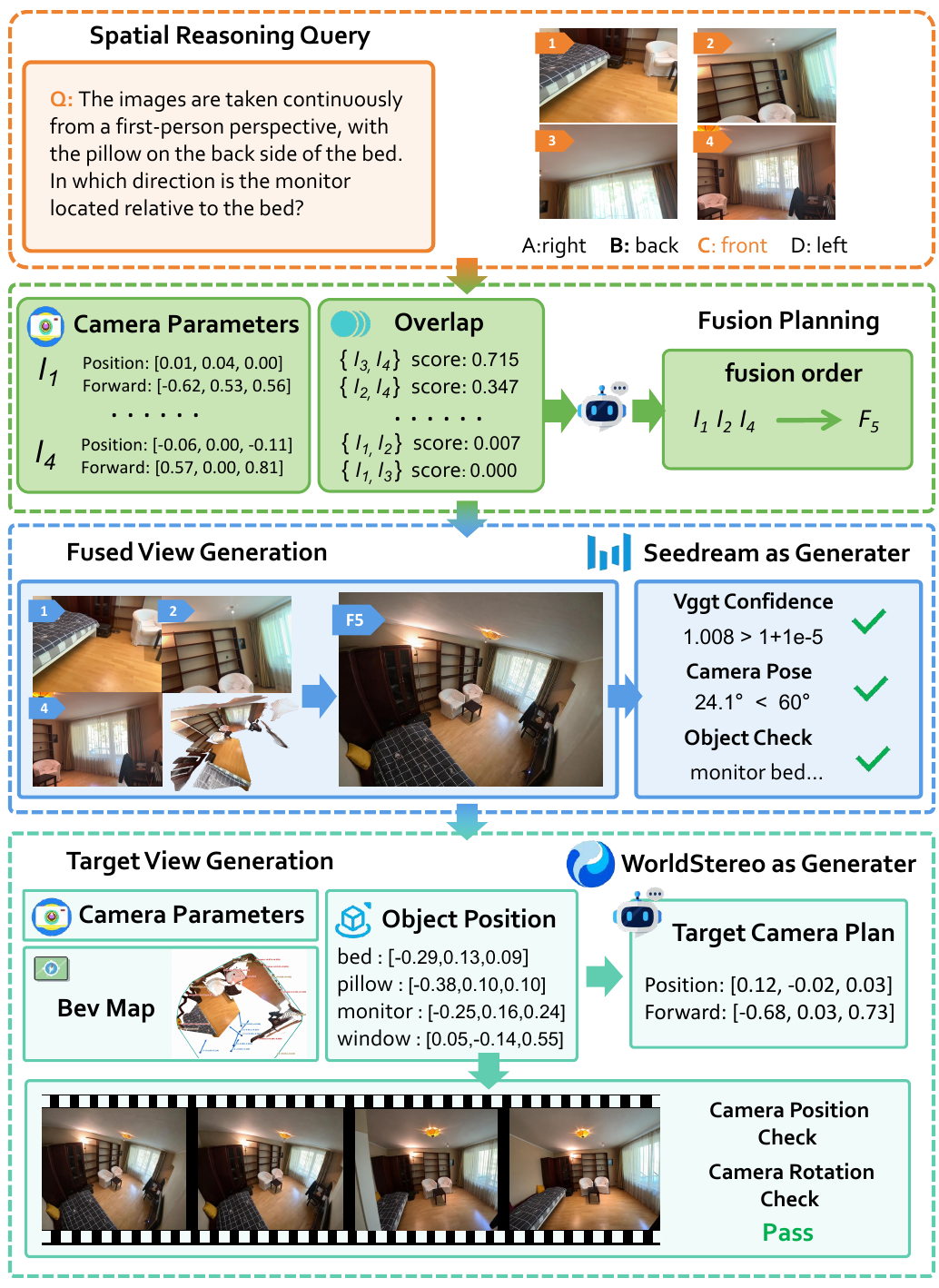}
    \caption{\textbf{Case Study \#2.}
    Our data pipeline combines fused observations with reconstructed scene geometry to plan a target camera pose.
    WorldStereo then synthesizes a target view, which is verified before being used to assess the monitor's position relative to the bed.}
    \label{fig:data_2}
\end{figure*}

\begin{figure*}[!tp]
    \centering
    \includegraphics[width=\textwidth,height=0.9\textheight,keepaspectratio]{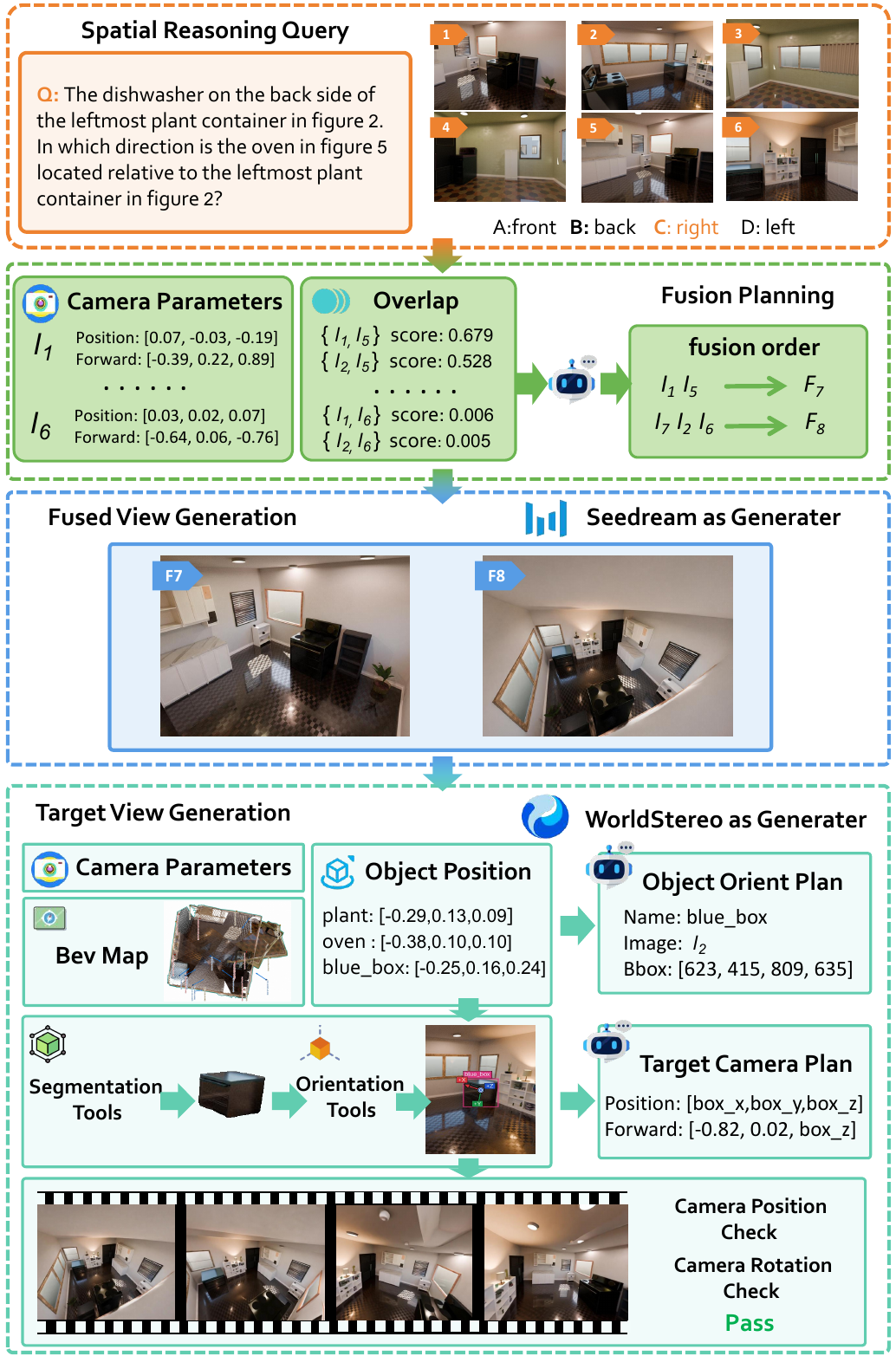}
    \caption{\textbf{Case Study \#3.}
    Our data pipeline queries segmentation and orientation tools to establish an object-centered reference frame before planning and synthesizing a target view.
    The resulting view supports reasoning about the oven's direction relative to the plant container.}
    \label{fig:data_3}
\end{figure*}

\newsavebox{\suppbagelreference}
\sbox{\suppbagelreference}{\includegraphics[width=\textwidth,height=0.9\textheight,keepaspectratio]{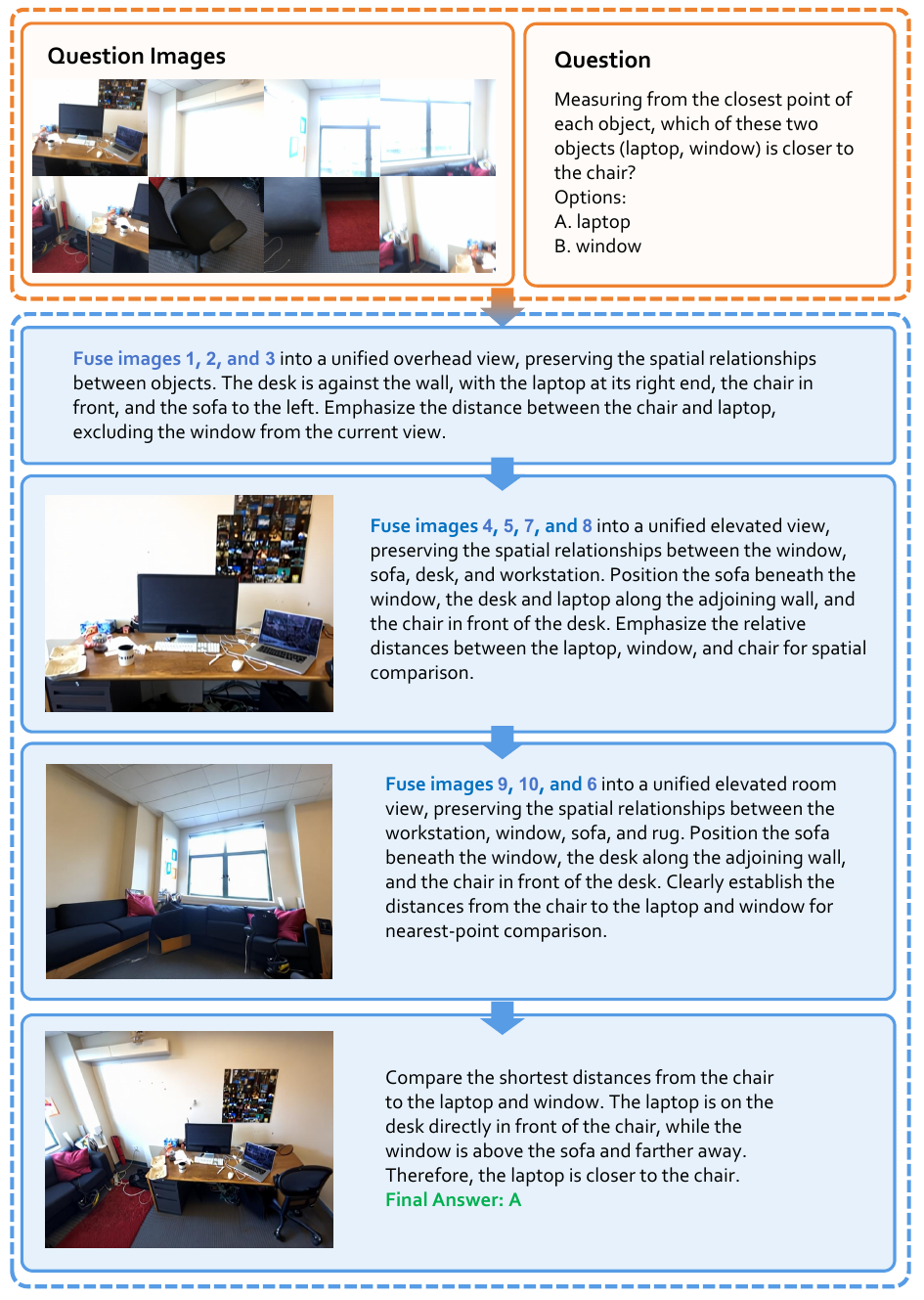}}

\begin{figure*}[!tp]
    \centering
    \usebox{\suppbagelreference}
    \caption{\textbf{Case Study \#4.}
    The fine-tuned BAGEL model progressively fuses multiple observations to compare the shortest distances from the chair to the laptop and window, concluding that the laptop is closer.}
    \label{fig:bagel_1}
\end{figure*}

\begin{figure*}[!tp]
    \centering
    \includegraphics[width=\wd\suppbagelreference]{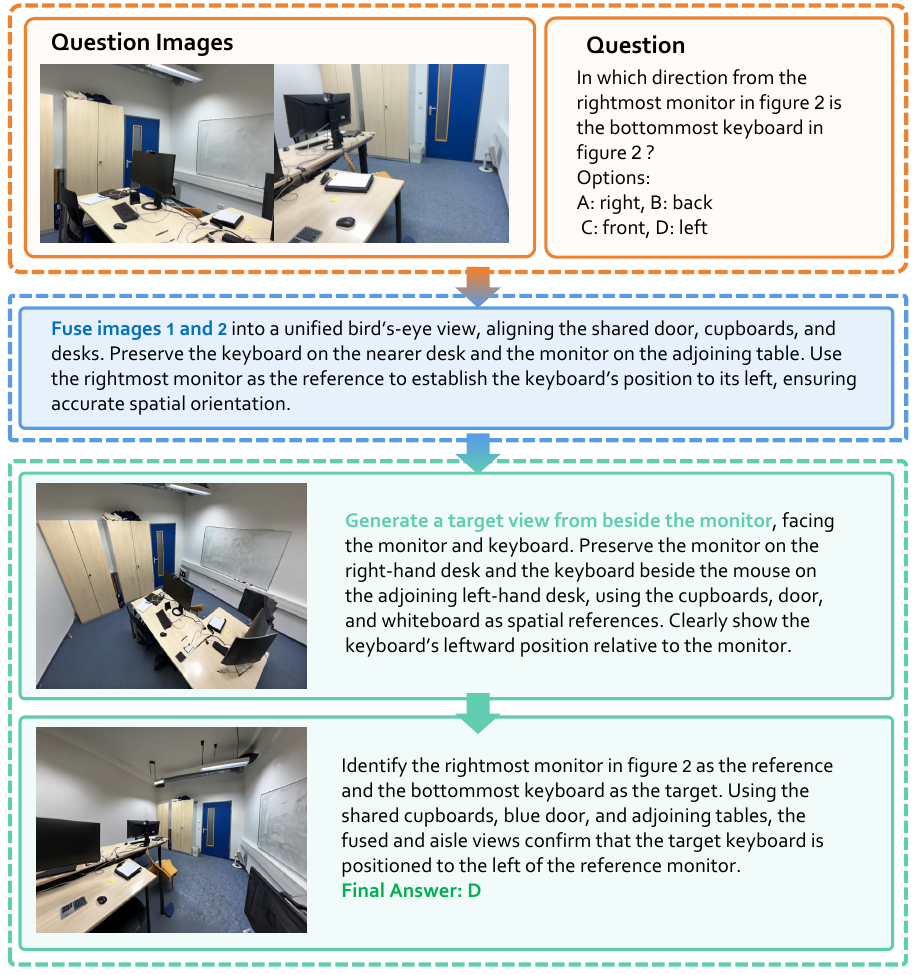}
    \caption{\textbf{Case Study \#5.}
    The fine-tuned BAGEL model first fuses the input views and then generates a target view that brings the monitor and keyboard into a common spatial context, identifying the keyboard as being to the left of the monitor.}
    \label{fig:bagel_2}
\end{figure*}

\begin{figure*}[!tp]
    \centering
    \includegraphics[width=\wd\suppbagelreference]{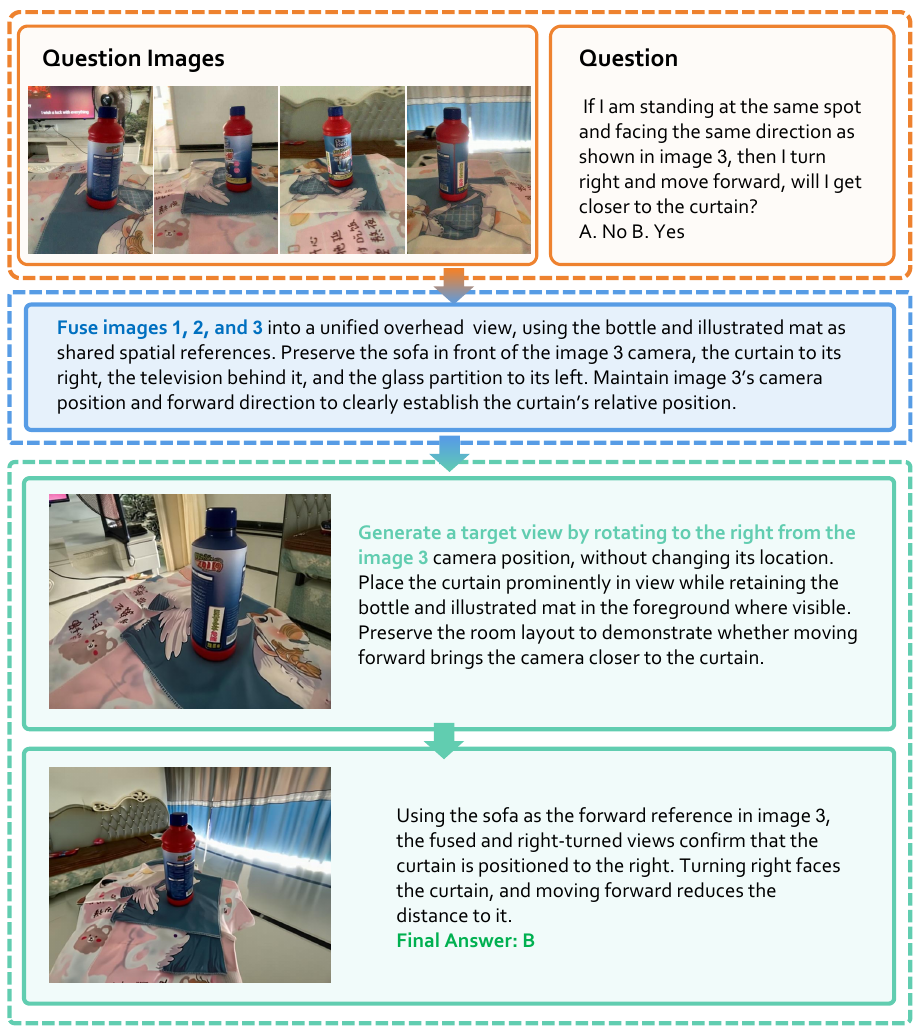}
    \caption{\textbf{Case Study \#6.}
    The fine-tuned BAGEL model combines scene fusion with a target view after a rightward camera rotation to reason about the hypothetical camera movement, concluding that turning right and moving forward brings the observer closer to the curtain.}
    \label{fig:bagel_3}
\end{figure*}


\end{document}